\documentclass[11pt]{article}

\usepackage[preprint]{acl}
\usepackage{times}
\usepackage{latexsym}
\usepackage[T1]{fontenc}
\usepackage[utf8]{inputenc}
\usepackage{microtype}
\usepackage{inconsolata}
\usepackage{graphicx}
\usepackage{booktabs}
\usepackage{makecell}
\usepackage{amsmath,amssymb}
\usepackage{xcolor}
\usepackage{colortbl}
\usepackage{adjustbox}
\usepackage[inline]{enumitem}
\definecolor{tint}{HTML}{FBEBE3}
\newcommand{\ns}[1]{\textcolor{gray}{#1}}
\newcommand{\lw}[1]{\textit{#1}}
\newcommand{\nmodels}{eight}

\newcommand{\ci}[2]{{\scriptsize\,(#1, #2)}}

\title{Whose Rule Is It Anyway? Shared Labels Mix and Names Separate\\ Source-Specific Rules in In-Context Learning}

\author{Xiang Ding\\
  Nagoya University\\
  \texttt{xiang.ding.i8@s.mail.nagoya-u.ac.jp}
  \And
  Tiancheng Xing\\
  Institute of Science Tokyo\\
  \texttt{xing.t.13fb@m.isct.ac.jp}}

\begin{document}
\maketitle

\begin{abstract}
Prompts often pool demonstrations from several sources, such as annotators who apply different rules with the same labels, and a model asked to label an input for one source should apply that source's rule.
Mechanistic accounts of in-context learning locate task information at the label positions of demonstrations, which suggests that letting the query read only the requested source's demonstrations isolates its rule.
We show that it does not.
While the prompt is processed, a source's label positions attend to the earlier answers of the other source, and when the sources share label words this path writes the other source's input--label association into the states that the query later reads.
In \nmodels{} models from four families, the other source's rule shifts the requested source's predictions by 0.14 to 1.50 nats even when the query cannot attend to it, and the shift vanishes when the sources use separate label words.
Patching only the keys of these answer messages predicts how shared words change the requested source's label states without any fitted parameter, and removing the edges in the ordinary forward pass reduces the cross-source effect in every model.
The same cross-source interaction also lets the model tell the rules apart: without it, predictions under conflicting rules fall to chance, and attention to the other source's name positions, which have read that source's demonstrations, restores most of the distinction.
Blocking only the answer-to-label path improves source-conditioned accuracy in every model.
Restricting the query also fails to isolate the requested source with real annotators whose rules only partly differ, with three label classes and with three sources.
\end{abstract}

\begin{figure}[t!]
\centering
\includegraphics[width=.92\columnwidth]{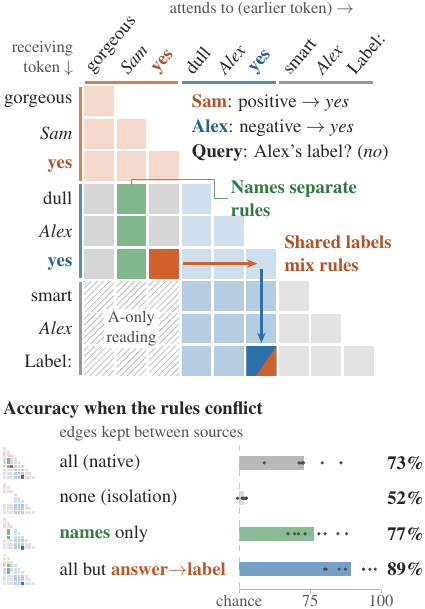}
\caption{Two annotators use the same labels with opposite rules.
Alex's label reads Sam's answer and absorbs Sam's rule (orange), and the query reads it from there (blue), so A-only reading (hatched) does not isolate Alex's rule.
Attention to Sam's name positions (green), which have read Sam's demonstrations, keeps the rules apart.
Bottom: accuracy under conflicting rules (bars: mean of \nmodels{} models; dots: single models).}
\label{fig:overview}
\end{figure}

\section{Introduction}

In-context learning lets a language model infer a task from a handful of demonstrations \citep{brown2020language}.
In practice the demonstrations in a prompt often come from more than one source.
Annotators disagree in systematic ways on subjective tasks, and the variation they produce is a signal to be modelled rather than noise to be averaged away \citep{plank-2022-problem,davani-etal-2022-dealing,sachdeva-etal-2022-measuring}.
A model asked how a particular annotator would label a new input could in principle be shown that annotator's examples alone, but individual annotators label few items: in the Measuring Hate Speech corpus the median annotator has labelled 12 comments outside the shared reference set.
Pooling the examples of several annotators gives the model more evidence wherever their rules agree, and the same holds for prompts that combine multi-user histories or retrieved documents with their own conventions.
In a pooled prompt, however, each source's examples encode a different rule over the same label words, and the model has to apply the rule of the source it is asked about.
Figure~\ref{fig:overview} shows a minimal case with two annotators of movie reviews who use \lw{yes} for opposite sentiments.

Mechanistic studies of in-context learning describe how a demonstrated rule reaches the prediction.
Information about each input flows into the label position of its demonstration while the prompt is processed, and the query later retrieves the task from these label positions \citep{wang-etal-2023-label,cho2025revisitingincontextlearninginference}.
This account suggests a direct way to make a model use one source's rule, and one that context-isolation methods implement for other purposes \citep{ratner-etal-2023-parallel}: restrict the query to the demonstrations of the requested source, so that the label positions of other sources are never read.
Pooled prompts are thus also a natural test of the account itself.

The states at a label position, however, are themselves computed by attending to everything earlier in the prompt.
Demonstrations are contextualized by the demonstrations that precede them before their information is aggregated \citep{bakalova2025contextualizethenaggregatecircuitsincontextlearning}, and in a pooled prompt the preceding demonstrations include those of the other source.
If the label positions of one source take in the rule of another, a query that reads only the requested source still receives the other source's rule, now located at the requested source's positions.
It also raises a second question.
A model that answers correctly for each source must at some point associate each rule with its source, and the interactions between sources during prompt processing are a natural place for that to happen.
This paper asks how the computation that processes a multi-source prompt mixes the sources' rules, and how it separates them.

We study prompts in which two sources follow different conventions for the same task, change one source's rule while holding the other source's demonstrations and the query fixed, and intervene on attention in \nmodels{} frozen models from the Qwen3, Mistral, Llama and Gemma families with 2B to 70B parameters.
We separate two stages of the computation: the \emph{formation} of demonstration states while the prompt is processed, and their \emph{reading} by the query.

When the two sources share label words, the other source's rule shifts the model's predictions for the requested source by 0.14 to 1.50 nats even when the query cannot attend to the other source, and in five of the eight models this costs 2.3 to 7.4 points of accuracy when the rules conflict (\S\ref{sec:observation}).
The shift travels mainly through attention from the requested source's label positions to the earlier \emph{answers} of the other source (\S\ref{sec:path}).
Without cross-source formation, however, the model can no longer tell the rules apart, and attention to the other source's name positions, after they have read that source's demonstrations, restores most of the distinction (\S\ref{sec:consequences}).
Restricting the query also fails to isolate the requested source with real annotators whose rules only partly differ, with three label classes and with three sources (\S\ref{sec:general}).

Our contributions are as follows.
(1) We show that restricting the query to one source does not isolate that source's rule in pooled prompts with shared label words, and we identify the answer-to-label attention path that carries the other source's rule, with a prediction that needs no fitted parameters and with necessity and sufficiency tests in the native computation.
(2) We show that the same cross-source formation that mixes the rules is what allows the model to assign them to their sources, through attention to name positions that bind each source to its demonstrations, so that isolating the sources completely leaves the rules learned but unusable.
(3) We show that blocking a single attention path during formation improves source-conditioned accuracy in all \nmodels{} models, that shared information about the sources helps only through formation, and that restricting the query also fails to isolate a source with real annotators, more label classes and more sources.

\section{Setup}
\label{sec:setup}

\paragraph{Sources and rules.}
Each prompt contains demonstrations from two sources, A and B, eight from each in random interleaved order, followed by queries.
A demonstration consists of a comment, the name of the annotator, and a label word (Figure~\ref{fig:overview}). A query has the same fields and ends after \texttt{Label:}, so the model's next token is its answer.
Each source follows a rule, its \emph{convention}, which states which of its two label words it uses for positive inputs, and the model has to infer each convention from the demonstrations.
In the \emph{same-convention} world both sources map positive inputs to the same word, and in the \emph{opposite-convention} world they map them to different words.
With \emph{shared} label words both sources answer with \lw{no}/\lw{yes}, and with \emph{separate} label words B answers with \lw{pass}/\lw{flag} while A keeps \lw{no}/\lw{yes}.
In every comparison A's comments, labels and positions and the queries stay fixed, and only B's demonstrations change.

\paragraph{Data.}
The main experiments use the most extreme classes of SST-5 \citep{socher-etal-2013-recursive} as positive and negative movie reviews.
Demonstrations come from the training split, and queries from the validation split during development and from the test split for all reported results.
Controlled experiments use templated restaurant reviews, which let us keep B's label sequence and comment set fixed while reassigning comments between classes.
A further variant has comments with independent food and service sentiment and sources that differ in the aspect they judge.
Section~\ref{sec:general} adds real annotators of the Measuring Hate Speech corpus \citep{sachdeva-etal-2022-measuring}, three-class rules and three sources (Appendix~\ref{app:materials}).

\paragraph{Models.}
We use Qwen3-8B, 14B and 32B \citep{yang2025qwen3}, Mistral-7B-v0.3 \citep{jiang2023mistral}, Llama-3.1-8B and 70B \citep{grattafiori2024llama} and Gemma-2-2B and 9B \citep{gemma2024gemma2}, without chat templates and with frozen weights, FP32 computation and exact attention (Appendix~\ref{app:models}).
The core analyses use all eight models and some follow-up analyses a subset (Table~\ref{tab:coverage}).

\begin{table}[t]
\centering\small
\setlength{\tabcolsep}{3pt}
\adjustbox{max width=\columnwidth}{\begin{tabular}{@{}lc@{}}
\toprule
Analysis & Models \\
\midrule
Cross-source effect, reconstruction (\S\ref{sec:observation}, \S\ref{sec:path}) & 8 \\
Native operation, association on SST-5 (\S\ref{sec:path}) & 8 \\
Separating the sources, edge types (\S\ref{sec:consequences}) & 8 \\
Layer bands, label-word swap & 6 \\
Renormalization controls, names seeing only themselves & 6 \\
Grouping by source, attention by word and class & 6 \\
Real annotators, three classes, three sources (\S\ref{sec:general}) & 6 \\
Two-aspect reviews, cache composition & 4 \\
Public word-set table & 3 \\
Association on controlled reviews, Measuring Hate Speech & 2 \\
\bottomrule
\end{tabular}}
\caption{Number of models per analysis. Subsets drop the largest models first: six leave out Qwen3-32B and Llama-3.1-70B, four are Qwen3-8B and 14B, Mistral-7B and Llama-3.1-8B, three drop Qwen3-14B from these, and two are Qwen3-8B and Mistral-7B.}
\label{tab:coverage}
\end{table}

\paragraph{Formation and reading.}
The \emph{label position} of a demonstration is the first token of its label word, and its \emph{answer tokens} are the label word and the line breaks after it.
Under causal attention, the states at each demonstration token are computed from all earlier tokens.
We call this computation the \emph{formation} of demonstration states, and the query's attention to them \emph{reading}.
We intervene on either stage by removing attention edges: at every layer and head, the attention score from a receiving token to a set of earlier tokens is set to $-\infty$ before the softmax, the remaining attention is renormalized, and all later states are recomputed.
\emph{A-only reading} removes the edges from every query token to all of B's tokens, so that the query reads only the shared header and A's demonstrations.
Interventions on formation remove edges between the two sources' demonstrations and are described where they are used.

\paragraph{Measuring a cross-source effect.}
Let $z(q)$ be the logit of A's second label word minus that of its first at query $q$, and $g_A(q)\in\{-1,+1\}$ the sign of A's correct answer.
The effect of B's convention on A's predictions is
\begin{equation}
\Delta = \tfrac{1}{2}\,\mathbb{E}_q\!\left[g_A(q)\big(z_{\text{same}}(q)-z_{\text{opp}}(q)\big)\right],
\label{eq:delta}
\end{equation}
where the subscripts give B's convention and A's demonstrations are identical in both worlds.
$\Delta$ is measured in nats, and a positive value means that A's predictions are pulled toward B's convention: they are more correct when B agrees with A and less correct when it does not.
Accuracy counts a query as correct when the highest-scoring token in the full vocabulary is the requested source's correct label word, averaged over both requested sources, both convention worlds and all queries.

\paragraph{Evaluation.}
The unit of analysis is a prompt with its eight queries.
For each core experiment we fixed the conditions and analyses on 16 development prompts and then ran them once on 32 new prompts with new material, from which all reported numbers come; the analyses added later reuse these conditions, with readouts specified before running (Appendix~\ref{app:stats}).
Intervals are 95\% percentile intervals from 10{,}000 bootstrap resamples of prompts.
Analyses added after the confirmation runs are marked in the appendix, and code and result files for all experiments will be released.

\section{Restricting the query does not isolate a source}
\label{sec:observation}

\begin{figure*}[t]
\centering
\includegraphics[width=\textwidth]{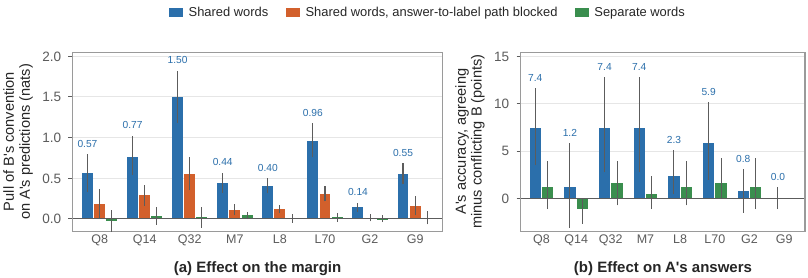}
\caption{B's convention reaches A's predictions when the query can read only A's demonstrations (A-only reading, SST-5).
(a) Pull of B's convention on A's margin ($\Delta$, Eq.~\ref{eq:delta}). Blocking the answer-to-label path during formation removes most of it, and with separate label words it vanishes.
(b) A's accuracy when B's convention agrees with A's minus when it conflicts, with A's demonstrations and the queries unchanged.
Q, M, L, G: Qwen3, Mistral, Llama-3.1, Gemma-2 with size in billions. Error bars: 95\% intervals over 32 prompts.}
\label{fig:leak}
\end{figure*}

When the query reads both sources, B's convention pulls A's predictions strongly, because the query sees B's demonstrations directly (Appendix~\ref{app:observation}).
A-only reading removes this direct access, yet B's convention still shifts A's predictions in all eight models (Figure~\ref{fig:leak}a).
In five of them the shift changes answers: A's answers are less accurate when B's convention conflicts with A's than when it agrees (Figure~\ref{fig:leak}b), although A's demonstrations and the queries are the same in both prompts.
In Qwen3-14B and the two Gemma models the shift stays within A's margin.
Changing B's demonstrations without changing B's association, by exchanging comments within the same class, produces no reliable shift (the intervals include zero in every model), so the effect reflects B's rule and not a change in B's text.
The same restriction leaves an effect in the controlled reviews (Table~\ref{tab:operation}) and on Measuring Hate Speech comments (Appendix~\ref{app:observation}).

The effect depends on the label words.
When B answers with \lw{pass}/\lw{flag}, the pull vanishes, although the query still reads the same A demonstrations and B's demonstrations still precede them, and the change per query falls close to the level produced by exchanging B's comments within class (Appendix~\ref{app:observation}).
What matters is whether the words are shared, not which words: when both sources answer with \lw{pass}/\lw{flag} the effect returns, and when A answers with \lw{pass}/\lw{flag} and B with \lw{no}/\lw{yes} it does not (Appendix~\ref{app:edges}).
Within each family the pull is larger in the larger model, also on identical prompts (Appendix~\ref{app:observation}).

Since the query in this setting reads only A's tokens, B's rule must reach the prediction through the states at A's positions, which were formed while B's demonstrations were in context, and the next section identifies the attention path that carries it.

\section{The answer-to-label path}
\label{sec:path}

A label position is the natural place to look.
It holds the task information that the query retrieves \citep{wang-etal-2023-label,cho2025revisitingincontextlearninginference}, and when it is computed it can attend to the answers of all earlier demonstrations, including B's.
We call the attention from A's label positions to B's earlier answer tokens the \emph{answer-to-label path}.
We test whether this path carries B's rule in three ways: whether it predicts the effect of B's label words, whether the native computation depends on it, and what it carries.

\begin{figure*}[t]
\centering
\includegraphics[width=\textwidth]{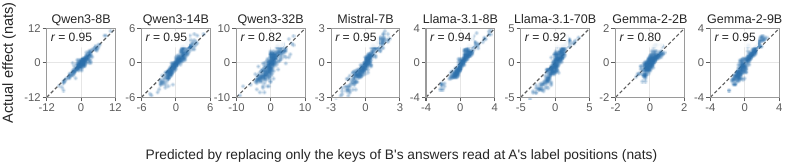}
\caption{Patching the answer-to-label path predicts how B's label words change A's label states (SST-5, A-only reading).
Each point is one query (32 prompts $\times$ 8 queries); the effect is the difference between B's two conventions of the change caused by replacing A's label states with those formed when B uses separate label words.
The prediction replaces only the keys that A's label positions read at B's answer tokens.
The dashed line is the identity: no parameter is fitted.}
\label{fig:reconstruction}
\end{figure*}

\subsection{The path predicts the effect of the label words}

If B's convention reaches A's label states through what they read at B's answers, then the change that separate label words make to A's label states should be reproduced by changing only these messages.
Both sides of this comparison are interventions on A's label states.
The \emph{effect} transplants the states of A's label tokens from a run in which B uses separate label words into the shared-word prompt.
The \emph{prediction} keeps the shared-word prompt and replaces only the keys (or keys and values) that A's label tokens read at B's answer tokens, at every layer, with those of the separate-word run, and all later states are recomputed.
Both are read out at the query's prediction for A as the difference between B's two conventions, which removes any shift that does not depend on B's rule, and the prediction has a coefficient of one and no fitted parameter \citep[cf.][]{zhang2024towards}.

Under A-only reading, the setting of \S\ref{sec:observation}, the prediction from keys alone matches the effect in every model ($r=0.80$ to $0.95$), with points along the identity line (Figure~\ref{fig:reconstruction}).
The prediction also holds when the query reads both sources, except partly in Llama-3.1-70B, whose A states then compete with B's directly readable states, and on Measuring Hate Speech comments (Appendix~\ref{app:reconstruction}).
Patching keys alone recovers most of the effect and patching values alone recovers less, so B's label words change where A's label positions attend among B's answers as well as what they receive.

\begin{table}[t]
\centering\small
\setlength{\tabcolsep}{4pt}
\adjustbox{max width=\columnwidth}{\begin{tabular}{@{}lccc@{}}
\toprule
 & \makecell{Effect with\\A-only reading} & \makecell{Reduction when\\path is removed} & \makecell{Effect with\\only the path} \\
\midrule
Qwen3-8B      & 1.14 & 0.55 & 0.73 \\
Qwen3-14B     & 1.63 & 0.56 & 0.56 \\
Qwen3-32B     & 1.71 & 0.89 & 0.39 \\
Mistral-7B    & 0.74 & 0.52 & 0.32 \\
Llama-3.1-8B  & 0.94 & 0.55 & 0.48 \\
Llama-3.1-70B & 0.98 & 0.59 & 0.40 \\
Gemma-2-2B    & 0.20 & 0.19 & 0.12 \\
Gemma-2-9B    & 0.79 & 0.50 & 0.30 \\
\bottomrule
\end{tabular}}
\caption{The answer-to-label path in the native computation (controlled reviews, shared label words, A-only reading).
Effect: $\Delta$ (Eq.~\ref{eq:delta}, nats).
Reduction: decrease of this effect when A's label positions cannot attend to B's answers during formation.
Only the path: effect when A's demonstrations can attend to B's only through this path (zero without it).
All 95\% intervals exclude zero (Appendix~\ref{app:operation}).}
\label{tab:operation}
\end{table}

\subsection{The native computation depends on the path}
\label{sec:native}

A successful prediction shows that the path can carry the effect, not that the model's own computation uses it.
We therefore intervene on the ordinary forward pass without any donor states (Table~\ref{tab:operation}).
Removing the answer-to-label path while the prompt is processed reduces the effect of B's rule under A-only reading by 35\% to 94\% in all eight models, and on SST-5 blocking it in both directions removes most of it (Figure~\ref{fig:leak}a, orange).
Conversely, when we block all attention from A's demonstrations to B's and then reopen only this path, B's rule again affects A's predictions, by a quarter to two thirds of the full effect.
Blocking the path in one quarter of the layers at a time shows where it acts: most of the reduction comes from the second quarter of the layers and none from the last, in each of the six models where we measured it (Appendix~\ref{app:edges}).
The path is thus both a substantial part of the native route and sufficient on its own to transmit B's rule.
The remainder of the effect travels through other cross-source edges, such as attention from A's comments to B's demonstrations.

Two controls show that the reduction is specific to B's answers.
Blocking A's label positions from A's \emph{own} earlier answers does not reduce the effect of B's rule in any model and increases it in seven of the eight (Appendix~\ref{app:operation}).
And because removing edges renormalizes the remaining attention, we compared the path with edges matched in number or in attention weight (Table~\ref{tab:controls}; Appendix~\ref{app:renorm}).
Blocking the same number of edges to other tokens of B, or the edges to B's most-attended other tokens, which carry a comparable share of the attention, leaves the effect and the accuracy nearly unchanged, whereas blocking the path lowers the effect and raises accuracy in every model.
Zeroing the answer edges after the softmax without renormalizing lowers the effect as much as removing them does; it raises accuracy in three models and lowers it in Gemma-2-2B (Appendix~\ref{app:renorm}).

\begin{table}[t]
\centering\small
\setlength{\tabcolsep}{2.4pt}
\adjustbox{max width=\columnwidth}{\begin{tabular}{@{}lc>{\columncolor{tint}}cccc>{\columncolor{tint}}cc@{}}
\toprule
 & \multicolumn{5}{c}{$\Delta$, A-only reading (nats)} & \multicolumn{2}{c}{Accuracy change} \\
\cmidrule(lr){2-6}\cmidrule(l){7-8}
 & Native & \makecell{Path\\blocked} & \makecell{Matched\\count} & \makecell{Matched\\weight} & \makecell{No re-\\normal.} & \makecell{Path\\blocked} & \makecell{Matched\\weight} \\
\midrule
Qwen3-8B & 0.63 & 0.24 & 0.63 & 0.61 & 0.27 & +6.9 & $-$0.3 \\
Qwen3-14B & 0.86 & 0.28 & 0.85 & 0.73 & 0.27 & +5.2 & 0.0 \\
Mistral-7B & 0.52 & 0.11 & 0.52 & 0.50 & 0.08 & +6.5 & +1.4 \\
Llama-3.1-8B & 0.61 & 0.15 & 0.61 & 0.58 & 0.08 & +10.5 & $-$0.1 \\
Gemma-2-2B & 0.18 & 0.08 & 0.18 & 0.17 & 0.03 & +4.1 & $-$0.3 \\
Gemma-2-9B & 0.70 & 0.18 & 0.70 & 0.66 & 0.14 & +7.2 & $-$0.1 \\
\bottomrule
\end{tabular}}
\caption{Is the effect of blocking specific to the answer edges? Edges matched in number or in attention weight leave $\Delta$ and accuracy nearly unchanged; zeroing the answer edges without renormalization lowers $\Delta$ as much as blocking them (SST-5, accuracy change in points with the query reading both sources; intervals in Appendix~\ref{app:renorm}).}
\label{tab:controls}
\end{table}

When the query can also read B directly, A's evidence competes with B's own states, and the net contribution of the path differs in sign between models (Appendix~\ref{app:operation}).

\subsection{The path carries the association, not only the words}
\label{sec:assoc}

Separating the label words changes both which words B uses and how B's answers relate to its comments, so the reconstruction alone does not show which of the two the path carries.
To isolate the association, we keep B's label sequence, positions and comment set fixed and reverse its association by exchanging comments between B's positive and negative demonstrations.
As a control we exchange the same number of comments within each class, which moves text without changing the association.
We patch only the answer messages that A's label positions receive from each modified prompt into the original prompt.

Messages from the reversed association change A's predictions more than messages from the control, in all eight models on SST-5 and in the two models tested on controlled reviews (Appendix~\ref{app:association}).
The answer messages transmit B's input--label association even though every label word stays in place.
The sign of this change differs between families (positive in the Qwen3, Mistral and Gemma models, negative in both Llama models): the path delivers B's association to A's label states, and how these states combine it with A's own demonstrations depends on the model.

When the two sources differ in the aspect they judge rather than in their convention, the answer messages predict the criterion-specific part of B's effect only partly ($r=0.67$ in Qwen3-14B; Appendix~\ref{app:criterion}).
Applying a criterion takes two steps, choosing which aspect of a comment matters and associating that aspect with a label, and the answer messages carry the association, whereas the choice of aspect also depends on how A's comments are encoded.

\section{Cross-source formation also separates the rules}
\label{sec:consequences}

If cross-source formation only leaked rules between sources, removing it should help.
We compare three ways of separating the sources on SST-5 (Table~\ref{tab:policies}).
\emph{Selective blocking} removes the answer-to-label path in both directions while the prompt is processed and keeps all other attention.
\emph{Complete isolation} removes all attention between the two sources' demonstrations while the prompt is processed, so that each source is encoded as if it were alone.
\emph{A-only reading} restricts the query, as in \S\ref{sec:observation}, and is applied for each requested source in turn, which requires knowing at query time which tokens belong to which source.

\begin{table}[t]
\centering\small
\setlength{\tabcolsep}{2.6pt}
\adjustbox{max width=\columnwidth}{\begin{tabular}{@{}lc>{\columncolor{tint}}cccc@{}}
\toprule
 & Native & \makecell{Selective\\blocking} & \makecell{Complete\\isolation} & \makecell{A-only\\reading} & \makecell{Instruc-\\tion} \\
\midrule
Qwen3-8B      & 84.9 & \textbf{+7.3}  & $-$9.9  & \ns{$-$0.4} & +2.3 \\
Qwen3-14B     & 89.9 & \textbf{+7.4}  & $-$14.9 & +3.8 & +1.7 \\
Qwen3-32B     & 88.0 & \textbf{+7.7}  & $-$12.7 & +5.9 & +5.7 \\
Mistral-7B    & 88.8 & +5.4  & $-$15.2 & \textbf{+6.0} & \ns{+1.0} \\
Llama-3.1-8B  & 81.3 & +9.5  & $-$6.1  & \textbf{+16.7} & +1.2 \\
Llama-3.1-70B & 88.5 & \textbf{+10.4} & $-$12.6 & +7.3 & +6.2 \\
Gemma-2-2B    & 85.3 & +2.5  & $-$10.6 & \textbf{+10.2} & \ns{$-$0.6} \\
Gemma-2-9B    & 89.9 & +7.7  & $-$14.8 & \textbf{+8.7} & \ns{+1.0} \\
\bottomrule
\end{tabular}}
\caption{Accuracy (\%) on SST-5 with shared label words, averaged over both requested sources and both convention worlds, and change in points under three ways of separating the sources and under a one-sentence instruction to use only the requested annotator's examples.
Bold: largest gain per model.
Gray: 95\% interval includes zero; all other changes exclude zero (Appendix~\ref{app:policies}).}
\label{tab:policies}
\end{table}

\begin{figure*}[t]
\centering
\includegraphics[width=\textwidth]{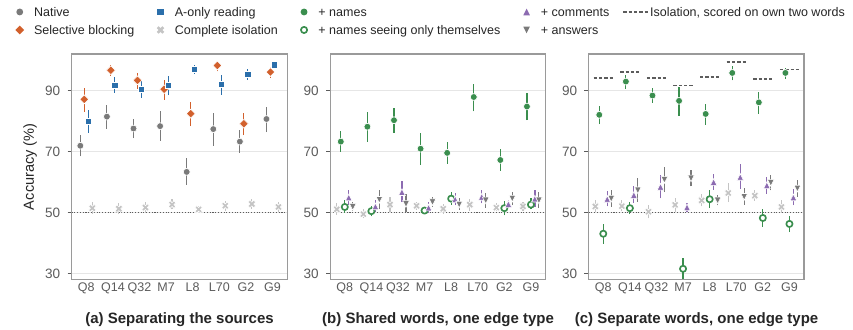}
\caption{What separates the two sources' rules (SST-5).
(a) Accuracy under conflicting conventions: complete isolation leaves the model at chance, while selective blocking raises accuracy above the native level.
(b, c) Starting from complete isolation, letting each source attend again to one type of the other source's tokens: its names, its comments or its answers.
Reopening the names restores most of the separation, but not when each name token can see only itself (hollow; six models; the restriction alone lowers accuracy under complete isolation in some models, and the gains are in Appendix~\ref{app:names}).
Panel (a) uses the prompts of Table~\ref{tab:policies}, panels (b, c) new prompts.
(b) Shared words, conflicting conventions; (c) separate words, full-vocabulary accuracy over both convention worlds, with the dashed line marking complete isolation scored on the requested source's own two words.
Error bars: 95\% bootstrap intervals.}
\label{fig:separation}
\end{figure*}

\paragraph{Selective blocking improves accuracy.}
Blocking the answer-to-label path improves accuracy in every model, by 2.5 to 10.4 points (Table~\ref{tab:policies}), and in seven of the eight it does so for each of the two requested sources separately.
The gain comes from prompts in which the sources' conventions conflict (Figure~\ref{fig:separation}a), while prompts with agreeing conventions, already near ceiling, are unaffected.
It also holds on the controlled reviews with two aspects, where the sources can differ in which aspect they judge (Appendix~\ref{app:policies}).
A-only reading helps some models more and others less; selective blocking needs no restriction of the query.
Relative to a prompt that contains only the requested source's demonstrations, selective blocking closes between a quarter (Gemma-2-2B) and nearly all (Llama-3.1-70B) of the gap left by pooling (Appendix~\ref{app:observation}).

\paragraph{Prompt-level alternatives help less.}
An explicit instruction to use only the requested annotator's examples helps less than selective blocking in seven of the eight models.
Grouping each source's demonstrations into one block, which we tested in six models, protects the block that comes first but roughly doubles the leak into the block that follows, and helps accuracy less than selective blocking in every model (Appendix~\ref{app:grouping}).
Separate label words remove the leak; we return to them in \S\ref{sec:discussion}.

\paragraph{Complete isolation makes the rules indistinguishable.}
Removing all cross-source attention during formation lowers accuracy below the native level in every model (Table~\ref{tab:policies}).
The breakdown by world explains why.
With agreeing conventions accuracy stays near ceiling, and with conflicting conventions it falls to chance (Figure~\ref{fig:separation}a).
The rules themselves are intact: complete isolation combined with A-only reading is as accurate as a single-source prompt (Appendix~\ref{app:policies}).
What complete isolation removes is the model's ability to use the source named in the query to choose between two rules that it has learned.
Selective blocking keeps this ability.

\paragraph{Separate label words show what is lost.}
With separate label words, complete isolation still leaves almost all answers correct when the decision is restricted to the requested source's two words, as in the native model (Figure~\ref{fig:separation}c, dashed).
The model's actual answers are correct only about half of the time, because in 42--47\% of queries it answers with the other source's words.
Without cross-source formation the model knows each rule but not which label space belongs to the source it is asked about.
Accuracy restricted to a source's own words, the usual way of scoring classification by in-context learning, would not reveal this failure.

\paragraph{Name positions do the separating.}
Complete isolation removes three kinds of cross-source attention at once: to the other source's comments, to its names and to its answers.
To find out which of them the model needs, we start from complete isolation and let every token of a source attend again to one kind of the other source's tokens, using new prompts (Figure~\ref{fig:separation}b, c; Appendix~\ref{app:edges}).
Reopening the names, about five tokens per demonstration, restores most of the separation, above the native prompt in five of the eight models, whereas reopening the comments, which contain several times more tokens, or the answers leaves accuracy near chance.
What complete isolation removes is therefore not context in general.

A name position, however, has itself attended to the earlier tokens of its source.
When each name token can attend only to itself and the header, reopening the names no longer helps in any of six models (Figure~\ref{fig:separation}b, c, hollow), and letting it also read its own demonstration's comment does not bring the gain back (Appendix~\ref{app:names}).
What separates the rules is therefore not the name tokens as such but the name positions after they have read that source's earlier demonstrations.
Each source's identity is bound to its demonstrations at these positions, the other source's demonstrations are encoded in view of this binding, and the name in the query then selects between the two rules.

\paragraph{Shared information helps through formation.}
If cross-source formation supplies the link between sources and their rules, explicit shared information should be able to replace it, and it should matter when that information is available.
With private cross-source attention blocked, we add before all demonstrations a public table that lists each source's two label words, and control separately whether demonstrations can read it during formation and whether the query can read it.
When only the demonstrations can read the table, full-vocabulary accuracy rises over a table with unrelated names in all three models tested; when only the query can read it, it does not (Figure~\ref{fig:schema} in Appendix~\ref{app:shared}).
The table helps by shaping how each source's demonstrations are encoded, not by being looked up at query time.
A table with the two sources' word sets swapped also helps in Qwen3-8B and Mistral-7B, though less than the correct table, so the demonstrations do not simply follow the table's assignment, and states of the two sources taken from two separate encodings of the same facts are used less well than states from one encoding (Appendix~\ref{app:shared}).

\section{Beyond two opposite binary rules}
\label{sec:general}

\begin{figure*}[t]
\centering
\includegraphics[width=\textwidth]{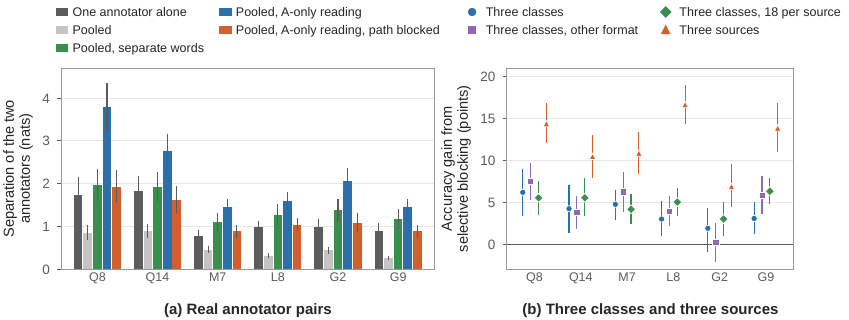}
\caption{(a) Separation of two real Measuring Hate Speech annotators on the comments where their labels differ (252 pairs). Pooling loses about half of the separation of a single-annotator prompt, A-only reading does not reproduce the single-annotator prompt, and blocking the answer-to-label path as well brings it close to that level.
(b) Change in accuracy from selective blocking with three label classes (SST-5 negative, neutral and positive) and with three sources.
Error bars: 95\% bootstrap intervals over pairs or prompts.}
\label{fig:general}
\end{figure*}

The experiments so far use two sources with fully opposite binary rules.
We tested the main findings in three broader settings on six models (Figure~\ref{fig:general}; Appendix~\ref{app:general}).

\paragraph{Real annotators.}
We paired annotators of the Measuring Hate Speech corpus who labelled the same comments and showed each with eight of their own labelled comments, so that the two rules come from real annotators and overlap where the annotators agree.
We chose 256 pairs who differ in how strict they are, so that a prompt with one annotator alone can tell them apart, and measure how far the model separates the two annotators on the 32\% of query comments where their labels differ (Appendix~\ref{app:materials}).
Pooling the two annotators in one prompt loses about half of the separation of a single-annotator prompt in every model (Figure~\ref{fig:general}a), while accuracy on the comments where the two agree is equal or higher than with one annotator alone (Appendix~\ref{app:general}).
A-only reading does not reproduce the single-annotator prompt: the other annotator's demonstrations still change the predictions, here pushing the two annotators further apart than a single-annotator prompt does.
Blocking the answer-to-label path as well brings the separation close to the single-annotator level, so with real annotators, too, the influence that A-only reading leaves travels through this path.
As in \S\ref{sec:consequences}, separate label words restore the separation and complete isolation removes it.
Unlike the opposite rules of \S\ref{sec:consequences}, selective blocking alone, with the query reading both annotators, changes the separation little ($-0.07$ to $0.15$ nats). A likely reason, which we have not tested, is that these annotators differ mainly in how strict they are overall, which the query can read directly from the other annotator's demonstrations.

\paragraph{Three label classes.}
With the negative, neutral and positive reviews of SST-5 and three shared label words, the two sources disagree on every class.
With nine demonstrations per source, A-only reading leaves a leak in five of the six models and separate label words remove it in all six; selective blocking improves accuracy in five models, also with a different prompt format, and with 18 demonstrations per source in all six (Figure~\ref{fig:general}b).
With 18 demonstrations per source the leak under A-only reading becomes too small to detect in four models, while blocking the path still improves accuracy when the query reads both sources.

\paragraph{Three sources.}
With a third source added to the prompt, B's convention still shifts A's predictions under A-only reading in all six models, and with separate words for B the shift vanishes or turns slightly negative, selective blocking improves accuracy in every model (Figure~\ref{fig:general}b), and reopening the names after complete isolation restores part of the separation.

\section{Discussion}
\label{sec:discussion}

\paragraph{How the path mixes the rules.}
Four observations identify the label word as the address that the path uses.
The effect appears whenever the sources share label words, whichever pair, and vanishes otherwise.
Patching keys alone reproduces most of the effect of separating the words, so the words change where A's label positions attend.
Reversing B's association while keeping its words changes what arrives through the path, so the path also carries content.
And in the six models where we measured it, sharing the label word raises the attention of A's label positions to an earlier answer 2.8 to 7.3 times more than sharing the class of the comment does (Appendix~\ref{app:attention}).
A label position thus treats earlier answers that carry its own label word as further instances of its label and takes in the input--label association stored with them, whichever source gave them.
When two sources share a word, both associations end up in the same states, and when their words differ there is nothing to match on.
This extends the role of label words as anchors \citep{wang-etal-2023-label,zheng-etal-2026-label} across sources.

\paragraph{Separate label words as a prompt-level fix.}
The account predicts the simplest fix: give each source its own label words.
With separate words the leak vanishes and native accuracy is 93--99\% (Appendix~\ref{app:policies}).
The fix has two requirements.
Each source must be allowed its own label set, which a task with a fixed output vocabulary may not permit.
And the sources must still be processed together, because under complete isolation the model often answers with the other source's words (\S\ref{sec:consequences}).

\paragraph{Two kinds of cross-source interaction.}
Formation passes two different things between the sources.
Through the answers it passes the other source's input--label association, which mixes the rules, and through the name positions it passes the binding between the other source and its demonstrations, which lets the query tell the rules apart.
The two travel on different tokens and can be separated by intervention, as selective blocking does.
Methods that encode sources independently, such as parallel context windows, remove both, and methods that only restrict what the query reads remove neither.
Selective blocking needs white-box access and the token ownership that structured prompts provide, so we use it to test the mechanism; it applies directly to methods that already control attention between separately encoded parts of a prompt.

\section{Related Work}
\label{sec:related}

\paragraph{Mechanisms of in-context learning.}
Information about demonstrations is aggregated at label positions and read out by the query \citep{wang-etal-2023-label,cho2025revisitingincontextlearninginference,cho2026mechanismtaskorientedinformationremoval}, after demonstrations are contextualized by earlier ones \citep{bakalova2025contextualizethenaggregatecircuitsincontextlearning}.
Task information is carried by function and task vectors \citep{todd2024function,hendel-etal-2023-context,wang2026fewshotexamplesaddup}, label words \citep{zheng-etal-2026-label} and representations that appear just in time \citep{li2025justintimedistributedtaskrepresentations}, and input--label mappings have been traced to specific heads \citep{sun-etal-2025-interpret,yu-ananiadou-2024-large,olsson2022context,crosbie-shutova-2025-induction}.
These studies analyse one task per prompt; in our prompts label positions also hold other sources' rules.

\paragraph{Labels and rules in context.}
Models use the input--label mapping of demonstrations to different degrees \citep{min-etal-2022-rethinking,kossen2024incontext}, larger models can follow flipped labels \citep{wei2023larger}, label words carry prior biases \citep{zhao2021calibrate}, and several tasks can be run in superposition from one prompt \citep{xiong2024everything,li-etal-2024-language,yang2026localizingtaskrecognitiontask}.
Conflicting demonstrations \citep{jiao2026understandingdynamicsdemonstrationconflict} and conflicts with prior knowledge \citep{li2026contextmisleadsincontextlearning} have been studied as errors, whereas our two rules are both legitimate.
Models also struggle to use representations learned in context \citep{lepori-etal-2026-language}, in line with rules that complete isolation leaves learned but unusable.

\paragraph{Binding, annotators and isolation.}
Models bind entities to attributes through binding IDs \citep{feng2024languagemodelsbindentities,dai-etal-2024-representational}, retrieve them through several interacting mechanisms \citep{gurarieh2026mixingmechanismslanguagemodels,thavarasa2026testroutelanguagemodels} and err when entities are contextualized late \citep{lepori-etal-2025-racing}. Linking a rule to its source is a binding problem of this kind, and in our prompts it is solved during formation at the sources' name positions.
Annotator disagreement carries information worth modelling \citep{plank-2022-problem,davani-etal-2022-dealing,santurkar2023whose}.
Parallel context windows and structured prompting encode groups of demonstrations separately \citep{ratner-etal-2023-parallel,hao2022structured}, and KV-cache reuse recomputes part of the attention between independently encoded documents \citep{yao2025cacheblendfastlargelanguage}. Our results show that such isolation keeps rules from mixing but also removes what assigns them to their sources.
Our interventions build on attention knockout and activation patching \citep{geva-etal-2023-dissecting,zhang2024towards}.

\section{Conclusion}

In a prompt that pools the demonstrations of several sources, the evidence at a source's positions is formed in the presence of the other sources, so where the query reads does not determine whose rule it uses.
When sources share label words, the other source's association reaches the requested source's label states through attention to its earlier answers.
The same interaction during prompt processing also links each rule to its source, through the other source's name positions, which is why complete isolation leaves the rules learned but unusable.
Separating the sources of a pooled prompt therefore comes down to choosing which cross-source interactions to keep, and removing only the answer-to-label path improved accuracy in every model.

\section*{Limitations}

Most of our sources follow conventions that we assign over real and templated comments, which lets us change one rule while holding everything else fixed.
The real annotators we tested were chosen because they differ in overall strictness, and for them selective blocking alone did not increase the separation; annotators who disagree in other ways, for example about particular target groups, may interact differently.
Our tasks have at most three classes, three sources and 18 demonstrations per source, all in English, and with more demonstrations per source the leak under A-only reading became smaller.
Our interventions act on attention edges across all heads, so they identify paths and the layers that carry them rather than individual heads.
The analyses added after the core experiments use six of the eight models, and the eight models differ in training recipe as well as size, so comparisons across sizes describe these checkpoints.

\section*{Ethical Considerations}

We analyse publicly released models and datasets under their licenses (Appendix~\ref{app:models}).
The Measuring Hate Speech corpus contains offensive language, and we show none of its comments in the paper.
The source-specific rules of our main experiments are synthetic and are not attributed to the original annotators.
The real-annotator experiment uses the anonymized annotator identifiers and labels that the corpus releases, no demographic information, and reports only aggregate results.
Modelling individual annotators can reproduce or reinforce their biases, for example an annotator's leniency toward hateful content about a particular group, and a model that follows one annotator's rule more closely makes such biases more consequential.
Work that builds on these findings to model individual annotators should examine what their labels encode and should not present a model's output as an identifiable person's judgment.
Our interventions require white-box access to a model and are tools for analysis.

\bibliography{references}

\appendix
\setcounter{dbltopnumber}{3}
\setcounter{topnumber}{3}
\renewcommand{\dbltopfraction}{0.95}
\renewcommand{\topfraction}{0.95}
\renewcommand{\textfraction}{0.05}
\renewcommand{\dblfloatpagefraction}{0.85}
\renewcommand{\floatpagefraction}{0.85}

\section{Models and computation}
\label{app:models}

Table~\ref{tab:models} lists the checkpoints.
The Qwen3 models are the released post-trained hybrid checkpoints and the Mistral and Llama models are base models. All are used as plain continuation models, without chat templates or generated reasoning.
All computations use PyTorch 2.8.0 and Transformers 4.57.6 with FP32 weights and activations, TF32 disabled, the eager (exact) attention implementation, no quantization, and no gradient updates.
Gemma-2 expects a beginning-of-sequence token, so for the Gemma models the prompt starts with it, and all other tokens are encoded as for the other models.
We use the models under their released licenses (Apache 2.0 for Qwen3 and Mistral, the Llama 3.1 Community License, and the Gemma Terms of Use), SST-5 as distributed for research use, and the Measuring Hate Speech corpus under CC BY 4.0, all for research purposes consistent with their intended use.
Qwen3-32B is split over two GPUs and Llama-3.1-70B over four GPUs of one node by contiguous layers.
Every intervention applies to all layers and all heads, and no layer or head is selected.

\begin{table}[!ht]
\centering\small
\setlength{\tabcolsep}{3pt}
\adjustbox{max width=\columnwidth}{\begin{tabular}{@{}lrl@{}}
\toprule
Checkpoint & Params & Revision \\
\midrule
Qwen/Qwen3-8B & 8.2B & \texttt{b968826d} \\
Qwen/Qwen3-14B & 14.8B & \texttt{40c06982} \\
Qwen/Qwen3-32B & 32.8B & \texttt{9216db57} \\
mistralai/Mistral-7B-v0.3 & 7.2B & \texttt{caa1feb0} \\
NousResearch/Meta-Llama-3.1-8B & 8.0B & \texttt{1f47e50c} \\
meta-llama/Llama-3.1-70B & 70.6B & \texttt{349b2ddb}$^\dagger$ \\
google/gemma-2-2b & 2.6B & \texttt{c5ebcd40} \\
google/gemma-2-9b & 9.2B & \texttt{33c19302} \\
\bottomrule
\end{tabular}}
\caption{Model checkpoints (Hugging Face revisions, first eight characters).
$^\dagger$Loaded from the public mirror \texttt{NousResearch/Meta-Llama-3.1-70B}, whose 30 weight shards are byte-identical to this official revision.}
\label{tab:models}
\end{table}

Before scoring, we check for each model that every label word, with its leading space, is a single token; that scoring a query from the cached prompt agrees with scoring the full token sequence (maximum difference below $10^{-4}$ nats); that patching a run with its own states changes nothing; and that every attention mask is applied at every layer.
The experiments used about 135 GPU-hours, most of them for the 32B and 70B models.
No model is trained or fine-tuned, so there is no hyperparameter search: the experimental choices are the prompt format, the label words, eight demonstrations per source and the seeds for prompt construction (120001/120101, 121001/121101, 123001/123101 and 132001/132101 for the development and confirmation prompts of the four main experiments; 135001 for the annotator pairs, 136101 and 137101 for the three-source and three-class prompts), all fixed before the confirmation runs. Predictions are the highest-scoring next token, without sampling.

\section{Materials and prompt format}
\label{app:materials}

\paragraph{Prompt format.}
Every prompt starts with the header \texttt{Below are comments and the labels that individual annotators gave them.} followed by a blank line.
Each demonstration has three lines, \texttt{Comment:}, \texttt{Annotator:} and \texttt{Label:}, followed by a blank line, and each query ends after \texttt{Label:}.
The header, each demonstration up to the colon after \texttt{Label}, the label word and the separator are tokenized separately and concatenated, so that token boundaries are identical across all conditions that are compared.
The \emph{label position} of a demonstration is the first token of its label word, and its \emph{answer tokens} are the label word and the following separator tokens.
A source owns every token of its demonstrations, and the header belongs to neither source.
Each prompt has eight demonstrations per source in random order and eight queries, four positive and four negative.
Source names, the order of demonstrations and the direction of A's convention vary across prompts and are balanced.
Queries are scored in a batch from a copy of the processed prompt, with left padding and explicit position indices.

\paragraph{SST-5.}
We use the original classes 0 (very negative) and 4 (very positive) of SST-5 \citep{socher-etal-2013-recursive}, remove duplicate texts within each split, and keep reviews of 5 to 64 tokens.
Demonstrations for development and confirmation prompts come from the two halves of the training split defined by the parity of a hash of the text.
Queries come from the validation split for development and from the test split for confirmation, excluding any text that also appears in the training or validation split.
In the main experiments both sources judge sentiment and differ only in convention.

\paragraph{Controlled reviews.}
Single-aspect reviews are generated from templates (\textit{The pizza was outstanding.}).
They allow B's rule to be reversed without changing B's label sequence or comment set: for B's eight demonstrations we sample two quartets matched in length, each with two positive and two negative comments, and exchange the comments across classes (reversing the association) or within classes (the control).
Two-aspect reviews mention food and then service with independently chosen sentiment (\textit{The pasta was delicious, but the waiter was rude.}). A always judges food, and B judges food or service under the same or the opposite convention, giving four worlds.

\paragraph{Data statistics.}
After filtering, the SST-5 demonstration pools contain 639 positive and 511 negative training reviews for development prompts and 624 and 560 for confirmation prompts, and the query pools contain 165 and 137 validation reviews and 396 and 276 test reviews.
Each experiment draws 16 development and 32 confirmation prompts, each with 16 demonstrations and eight queries (four positive, four negative), and scores every query for both requested sources under every condition.
All texts are in English: movie reviews (SST-5), comments from social media collected for hate-speech research (Measuring Hate Speech) and templated restaurant reviews.

\paragraph{Measuring Hate Speech.}
We group the corpus \citep{sachdeva-etal-2022-measuring} by comment, average the annotations, keep comments of at most 50 words with a mean hate-speech score of at least 1, and separate comments targeting race (race score at least 0.75, gender at most 0.1) from comments targeting gender (the reverse).
The two sources map the two target categories to \lw{safe}/\lw{toxic} with opposite conventions.
These rules are constructed and are not the rules of the original annotators. For these experiments we use only the comment texts and aggregated scores; the comments are public, contain offensive language by design, and are not shown in the paper.

\paragraph{Real annotator pairs.}
For \S\ref{sec:general} we use the individual annotations of the same corpus with the anonymized annotator identifiers it releases, and no demographic information.
Labels are binary (\lw{safe} for a hate-speech rating of 0, \lw{toxic} for 2; comments rated 1 are dropped) and comments have at most 60 words.
A pair of annotators is eligible if they labelled at least six common comments, disagree on at least one of them, and each labelled at least eight further comments; the 70 reference comments that nearly all annotators labelled are excluded. Up to eight common comments are the queries, and each annotator's eight demonstrations are drawn from the other comments they labelled, with their own labels and without overlap between the two annotators.
Names are mapped to \textit{Alex} and \textit{Sam} at random, and the 16 demonstrations are interleaved.
We measure each annotator's strictness as the mean difference between their label and the average label of the other annotators of the same comment, computed on comments outside the pair's queries, keep the 360 eligible pairs (of 1{,}749) with the largest difference in strictness as a pool, and draw 64 development and 256 confirmation pairs from it in random order (seed 135001).
The two annotators disagree on 32\% of the confirmation queries; 252 of the 256 pairs have at least one disputed query.
On a disputed query $q$ with labels $y_A(q)\neq y_B(q)$, the separation is $\tfrac12\,(z_A(q)-z_B(q))\,\mathrm{sign}(y_A(q)-y_B(q))$, where $z_A$ and $z_B$ are the margins of the requested annotator's second label word over the first (\lw{toxic} over \lw{safe} with shared words) when the query names A or B, averaged over the disputed queries of a pair and then over pairs. The single-annotator prompt contains only the requested annotator's eight demonstrations.
Across the corpus, the median annotator labelled 17 comments, 12 of them outside the 70 reference comments that nearly all annotators labelled.

\paragraph{Three label classes.}
We use the SST-5 classes 0, 2 and 4 (very negative, neutral and very positive) with the label words \lw{red}, \lw{green} and \lw{blue} (separate words for B: \lw{one}, \lw{two}, \lw{three}).
Each prompt assigns A a random mapping from classes to words, and B's mapping is A's composed with a cyclic shift, so the two sources disagree on every class.
In the agreeing world B's label words and positions stay the same and each of B's comments is replaced by a comment of matching length from the class that A's mapping assigns to that word.
Each source has three demonstrations per class (nine in total) or six (18), and there are four queries per class.
The second format replaces the header and the three field names (\textit{Below are movie reviews and the ratings that individual raters gave them.}; \texttt{Review:}, \texttt{Rater:}, \texttt{Rating:}) and keeps the texts.
$\Delta$ uses the log-probability of A's correct word normalized over the three label words.

\paragraph{Three sources.}
A third source C with eight demonstrations is added to the binary SST-5 prompts (24 interleaved demonstrations, names \textit{Alex}, \textit{Sam} and \textit{Kim} assigned at random).
B's convention changes between the two worlds as before, C's convention is fixed within a prompt and agrees with A's in half of the prompts, and A's and C's tokens are identical in both worlds.
Selective blocking removes the attention from each source's label positions to the answers of both other sources.

\section{Interventions}
\label{app:interventions}

\paragraph{Edge removal.}
To remove the attention from a set of receiving tokens to a set of sending tokens, we set the corresponding pre-softmax attention scores to $-\infty$ at every layer and head.
Each token always keeps its attention to itself, and the remaining attention is renormalized.
\emph{Removing the answer-to-label path} blocks the attention from A's label positions to all earlier answer tokens of B.
The own-answer control blocks the attention from A's label positions to A's earlier answer tokens.
\emph{Restoring only the path} starts from a prompt in which no token of A attends to any token of B, and reopens the attention from A's label positions to B's earlier answer tokens.
\emph{Selective blocking} applies the answer-to-label removal in both directions (B's answers to A's label positions and A's answers to B's label positions) and \emph{complete isolation} removes all attention between the tokens of the two sources; in both cases the header remains visible to everyone.
\emph{Restricted reading} removes the attention from every query token to all tokens of the unrequested source.

\paragraph{Patching the answer-to-label path.}
For the predictions in \S\ref{sec:path}, a donor prompt differs from the recipient in B's label words (or, in \S\ref{sec:assoc}, in B's comment assignment).
At each layer, A's label positions in the recipient compute their attention with the recipient's queries and the full causal mask, but with keys, values or both at B's answer tokens taken from the donor's cache at that layer, including its positional encoding.
Only the outputs of these receiving positions change, and all later layers and positions are recomputed.
The effect to be predicted transplants the complete cached states of A's label positions from the donor into the processed recipient prompt and keeps all other positions.
Both are evaluated with the query reading both sources and are compared through the difference between B's two conventions, with a coefficient of one.

\section{Statistics}
\label{app:stats}

For each prompt we average over its eight queries, and all intervals resample prompts (10{,}000 percentile bootstrap draws), keeping all queries, worlds, requested sources and conditions of a prompt together.
Differences between conditions are computed within each prompt before resampling.
Correlations for the reconstruction are computed over all query-level points and resampled by prompt.
For each core experiment, conditions and analyses were fixed on 16 development prompts and then run once on 32 new prompts with new material and new random seeds.
All numbers in the paper come from these confirmation prompts, and every condition of the core experiments is reported here or in the main text.

The analyses of Appendices~\ref{app:revision} and~\ref{app:general} were added after the core experiments. Each was specified in writing, with its readouts and decision criteria, before it was run, and reuses the conditions and readouts of the core experiments.
The controls of Appendix~\ref{app:revision} use the 32 confirmation prompts of Appendix~\ref{app:edges}, and the three-class and three-source experiments were run once on 32 new prompts without a separate development set.
For the real annotator pairs, a development batch with randomly chosen pairs failed its manipulation check (one annotator alone was not separable from the other), so we restricted the confirmation pairs to annotators who differ in strictness and made separation the primary readout before running them; the comparisons of A-only reading with the single-annotator prompt and with A-only reading plus selective blocking were added after we saw them in the development batch.
The second prompt format of the three-class experiment and the condition in which a name token also reads its own comment (Appendix~\ref{app:names}) were added before any confirmation result was seen.
Intervals for the annotator pairs resample pairs.
The result files of these experiments, with all conditions, will be released with the code.

\section{Additional results for Section~\ref{sec:observation}}
\label{app:observation}

Table~\ref{tab:app-leak} gives the values of Figure~\ref{fig:leak} with intervals, together with the control that exchanges B's comments within each class.
Table~\ref{tab:app-leak-matched} repeats the measurement for Qwen3-8B and Llama-3.1-8B on exactly the prompts used for Qwen3-32B and Llama-3.1-70B.
The accuracy differences in \S\ref{sec:observation} and Figure~\ref{fig:leak}b compare, for requests to A, prompts in which B's convention agrees with A's and prompts in which it conflicts. We computed this breakdown from the confirmation runs after they were completed.
Table~\ref{tab:app-acc-world} gives it for all eight models and both reading conditions.

\begin{table}[!ht]
\centering\small
\setlength{\tabcolsep}{2pt}
\adjustbox{max width=\columnwidth}{\begin{tabular}{@{}lcccc@{}}
\toprule
 & \multicolumn{2}{c}{A-only reading} & \multicolumn{2}{c}{Full reading} \\
\cmidrule(lr){2-3}\cmidrule(l){4-5}
 & Shared & Separate & Shared & Separate \\
\midrule
Qwen3-8B & +7.4\ci{3.5}{11.7} & \ns{+1.2\ci{$-$1.2}{3.9}} & +18.4\ci{11.7}{25.4} & \ns{+2.7\ci{$-$0.4}{6.2}} \\
Qwen3-14B & \ns{+1.2\ci{$-$3.1}{5.9}} & \ns{$-$1.2\ci{$-$2.7}{0.0}} & +10.5\ci{5.1}{17.2} & \ns{$-$0.4\ci{$-$1.6}{0.8}} \\
Qwen3-32B & +7.4\ci{2.7}{12.9} & \ns{+1.6\ci{$-$0.8}{3.9}} & +18.4\ci{12.9}{24.6} & \ns{+1.2\ci{0.0}{2.7}} \\
Mistral-7B & +7.4\ci{2.7}{12.9} & \ns{+0.4\ci{$-$1.2}{2.3}} & +19.5\ci{11.3}{28.1} & \ns{$-$0.8\ci{$-$3.9}{2.0}} \\
Llama-3.1-8B & +2.3\ci{0.4}{5.1} & \ns{+1.2\ci{$-$0.8}{3.9}} & +30.9\ci{23.8}{38.3} & \ns{+0.4\ci{$-$1.6}{2.7}} \\
Llama-3.1-70B & +5.9\ci{2.0}{10.2} & \ns{+1.6\ci{0.0}{4.3}} & +19.9\ci{12.9}{28.1} & \ns{$-$0.4\ci{$-$1.6}{0.8}} \\
Gemma-2-2B & \ns{+0.8\ci{$-$1.6}{3.1}} & \ns{+1.2\ci{$-$1.2}{4.3}} & +26.6\ci{17.6}{36.3} & \ns{+1.2\ci{$-$1.6}{5.1}} \\
Gemma-2-9B & \ns{+0.0\ci{$-$1.2}{1.2}} & \ns{+0.0\ci{0.0}{0.0}} & +19.9\ci{12.5}{28.1} & \ns{+0.8\ci{0.0}{2.3}} \\
\bottomrule
\end{tabular}}
\caption{A's accuracy when B's convention agrees with A's minus when it conflicts (points, SST-5). Gray: interval includes zero.}
\label{tab:app-acc-world}
\end{table}
Table~\ref{tab:app-flip}, also computed after the confirmation runs, reports how much A's margin changes per query between B's two conventions regardless of direction.
With separate words this change is close to the change caused by exchanging B's comments within class, though slightly larger in some models, so the effect of B's convention largely vanishes in magnitude as well as on average.
Flip rates of A's answers are low throughout and are reported for completeness.

\begin{table*}[t]
\centering\small
\adjustbox{max width=\textwidth}{\begin{tabular}{@{}lccccccc@{}}
\toprule
 & \multicolumn{3}{c}{Per-query $|\Delta z|/2$ (nats)} & \multicolumn{3}{c}{A answers flipped (\%)} & Single source \\
\cmidrule(lr){2-4}\cmidrule(lr){5-7}\cmidrule(l){8-8}
 & Shared & Separate & Separate, within-class & Shared & Separate & Shared, within-class & accuracy (\%) \\
\midrule
Qwen3-8B & 0.89\ci{0.72}{1.08} & 0.41\ci{0.34}{0.49} & 0.32\ci{0.26}{0.37} & 9.8\ci{6.2}{13.7} & 3.5\ci{1.6}{5.9} & 7.4\ci{4.3}{10.5} & 95.5\ci{93.9}{97.0} \\
Qwen3-14B & 0.85\ci{0.64}{1.09} & 0.31\ci{0.26}{0.36} & 0.20\ci{0.17}{0.24} & 5.1\ci{1.6}{9.4} & 1.2\ci{0.0}{2.7} & 2.3\ci{0.4}{4.7} & 97.9\ci{96.4}{99.0} \\
Qwen3-32B & 1.58\ci{1.28}{1.88} & 0.41\ci{0.33}{0.49} & 0.32\ci{0.28}{0.37} & 9.8\ci{5.5}{14.8} & 3.1\ci{1.2}{5.5} & 7.4\ci{3.9}{11.3} & 98.6\ci{97.8}{99.4} \\
Mistral-7B & 0.47\ci{0.36}{0.59} & 0.14\ci{0.12}{0.17} & 0.13\ci{0.10}{0.17} & 7.4\ci{2.3}{13.3} & 1.2\ci{0.0}{3.1} & 4.3\ci{1.2}{8.2} & 98.5\ci{97.5}{99.4} \\
Llama-3.1-8B & 0.42\ci{0.34}{0.51} & 0.16\ci{0.13}{0.19} & 0.10\ci{0.08}{0.13} & 2.3\ci{0.4}{5.1} & 2.0\ci{0.0}{4.7} & 0.8\ci{0.0}{2.0} & 98.9\ci{98.0}{99.7} \\
Llama-3.1-70B & 0.97\ci{0.77}{1.18} & 0.15\ci{0.13}{0.19} & 0.14\ci{0.11}{0.18} & 5.9\ci{2.0}{10.5} & 1.6\ci{0.0}{4.3} & 3.9\ci{1.2}{7.4} & 99.3\ci{98.4}{100.0} \\
Gemma-2-2B & 0.17\ci{0.14}{0.22} & 0.11\ci{0.09}{0.14} & 0.09\ci{0.07}{0.11} & 3.1\ci{1.2}{5.5} & 2.7\ci{0.8}{5.9} & 2.0\ci{0.4}{3.5} & 94.8\ci{92.4}{97.2} \\
Gemma-2-9B & 0.58\ci{0.47}{0.71} & 0.18\ci{0.14}{0.24} & 0.10\ci{0.07}{0.14} & 0.8\ci{0.0}{2.0} & 0.0\ci{0.0}{0.0} & 0.8\ci{0.0}{2.0} & 98.6\ci{97.2}{99.8} \\
\bottomrule
\end{tabular}}
\caption{Magnitude of the effect of B's convention on A under A-only reading (SST-5): mean absolute half-difference of A's margin per query and the share of A's answers that change between B's two conventions, with the within-class exchange as control. Last column: accuracy of prompts that contain only the requested source's demonstrations (shared words).}
\label{tab:app-flip}
\end{table*}
On Measuring Hate Speech comments with \lw{safe}/\lw{toxic} as shared label words and A-only reading, reversing B's convention changes 17.6\% (12.1--23.8) of Qwen3-8B's answers for A, with a mean absolute effect on A's margin of 0.73 nats.

\begin{table*}[t]
\centering\small
\adjustbox{max width=\textwidth}{\begin{tabular}{@{}lccccc@{}}
\toprule
 & \multicolumn{3}{c}{Shared label words} & Separate words & Control \\
\cmidrule(lr){2-4}\cmidrule(lr){5-5}\cmidrule(l){6-6}
 & Full reading & A-only reading & A-only, path blocked & A-only reading & within-class exchange \\
\midrule
Qwen3-8B & 2.45\ci{2.02}{2.89} & 0.57\ci{0.33}{0.79} & 0.18\ci{0.01}{0.37} & $-$0.03\ci{$-$0.17}{0.11} & $-$0.20\ci{$-$0.44}{0.02} \\
Qwen3-14B & 2.23\ci{1.88}{2.56} & 0.77\ci{0.53}{1.02} & 0.29\ci{0.16}{0.42} & 0.04\ci{$-$0.07}{0.14} & $-$0.21\ci{$-$0.45}{0.00} \\
Qwen3-32B & 2.89\ci{2.65}{3.11} & 1.50\ci{1.18}{1.82} & 0.55\ci{0.35}{0.76} & 0.02\ci{$-$0.11}{0.14} & 0.10\ci{$-$0.18}{0.36} \\
Mistral-7B & 1.39\ci{1.20}{1.59} & 0.44\ci{0.32}{0.56} & 0.11\ci{0.04}{0.19} & 0.04\ci{$-$0.00}{0.09} & 0.04\ci{$-$0.08}{0.15} \\
Llama-3.1-8B & 1.60\ci{1.48}{1.72} & 0.40\ci{0.32}{0.50} & 0.12\ci{0.07}{0.18} & 0.01\ci{$-$0.05}{0.06} & $-$0.02\ci{$-$0.13}{0.08} \\
Llama-3.1-70B & 2.15\ci{2.02}{2.28} & 0.96\ci{0.76}{1.17} & 0.31\ci{0.22}{0.41} & 0.02\ci{$-$0.03}{0.07} & $-$0.10\ci{$-$0.25}{0.07} \\
Gemma-2-2B & 0.97\ci{0.81}{1.13} & 0.14\ci{0.09}{0.19} & 0.01\ci{$-$0.03}{0.06} & 0.00\ci{$-$0.04}{0.04} & $-$0.04\ci{$-$0.08}{0.01} \\
Gemma-2-9B & 1.52\ci{1.37}{1.67} & 0.55\ci{0.43}{0.68} & 0.16\ci{0.04}{0.28} & 0.02\ci{$-$0.07}{0.09} & $-$0.03\ci{$-$0.17}{0.10} \\
\bottomrule
\end{tabular}}
\caption{Pull of B's convention on A's predictions ($\Delta$ in nats, SST-5) with 95\% intervals.
Control: B's comments are exchanged within each class, which leaves B's association unchanged (A-only reading, shared words).}
\label{tab:app-leak}
\end{table*}

\begin{table}[!ht]
\centering\small
\setlength{\tabcolsep}{2.5pt}
\adjustbox{max width=\columnwidth}{\begin{tabular}{@{}lccc@{}}
\toprule
 & Full & A-only & A-only, blocked \\
\midrule
Qwen3-8B & 2.52\ci{2.10}{2.92} & 0.65\ci{0.42}{0.88} & 0.19\ci{0.07}{0.31} \\
Qwen3-32B & 2.89\ci{2.65}{3.11} & 1.50\ci{1.18}{1.82} & 0.55\ci{0.35}{0.76} \\
Llama-3.1-8B & 1.60\ci{1.50}{1.71} & 0.57\ci{0.43}{0.71} & 0.19\ci{0.14}{0.25} \\
Llama-3.1-70B & 2.15\ci{2.02}{2.28} & 0.96\ci{0.76}{1.17} & 0.31\ci{0.22}{0.41} \\
\bottomrule
\end{tabular}}
\caption{$\Delta$ (nats) on identical prompts within each family.}
\label{tab:app-leak-matched}
\end{table}

\section{Additional results for Section~\ref{sec:path}}

\subsection{Reconstruction}
\label{app:reconstruction}

Table~\ref{tab:app-recon} reports the reconstruction for each channel and reading condition.
The runs contained key patching and label-state transplants under A-only reading as conditions from the start; their reconstruction statistics in Figure~\ref{fig:reconstruction} were computed after the confirmation runs, with the same definitions as the full-reading statistics.
Patching keys alone predicts the effect nearly as well as patching keys and values, and patching values alone predicts it less well in every model.
The last column uses B states formed with separate label words as the reading background, which also gives high correlations.
Without taking the difference between B's two conventions, the KV correlations range from 0.79 to 0.96, except for Llama-3.1-70B (0.62).
On Measuring Hate Speech comments the KV correlations of the convention difference are 0.985 for Qwen3-8B and 0.977 for Mistral-7B, with key-only correlations of 0.969 and 0.966.

\begin{table}[!ht]
\centering\small
\setlength{\tabcolsep}{2.4pt}
\adjustbox{max width=\columnwidth}{\begin{tabular}{@{}lcccccccc@{}}
\toprule
 & A-only K & K & V & KV & KV interval & RMSE & Zero & Sep. \\
\midrule
Qwen3-8B & 0.95 & 0.91 & 0.81 & 0.93 & 0.87--0.97 & 1.36 & 3.66 & 0.98 \\
Qwen3-14B & 0.95 & 0.93 & 0.56 & 0.97 & 0.94--0.98 & 0.52 & 1.95 & 0.98 \\
Qwen3-32B & 0.82 & 0.86 & 0.52 & 0.92 & 0.88--0.95 & 1.10 & 2.83 & 0.92 \\
Mistral-7B & 0.95 & 0.91 & 0.63 & 0.95 & 0.92--0.97 & 0.34 & 1.05 & 0.93 \\
Llama-3.1-8B & 0.94 & 0.89 & 0.69 & 0.93 & 0.87--0.96 & 0.31 & 0.84 & 0.94 \\
Llama-3.1-70B & 0.92 & 0.65 & 0.47 & 0.72 & 0.53--0.83 & 0.76 & 1.06 & 0.84 \\
Gemma-2-2B & 0.80 & 0.94 & 0.88 & 0.98 & 0.97--0.99 & 0.17 & 0.70 & 0.95 \\
Gemma-2-9B & 0.95 & 0.97 & 0.84 & 0.99 & 0.98--0.99 & 0.36 & 1.62 & 0.96 \\
\bottomrule
\end{tabular}}
\caption{Correlation between predicted and actual effects of B's label words on A's label states (difference between B's conventions, SST-5). A-only K: key patching with A-only reading (Figure~\ref{fig:reconstruction}); the other columns read both sources.
RMSE: error of the KV prediction (nats); Zero: error of predicting no effect; Sep.: KV correlation with B's separate-word states as reading background.}
\label{tab:app-recon}
\end{table}

\subsection{Native operation}
\label{app:operation}

Table~\ref{tab:app-op-gate} gives the values of Table~\ref{tab:operation} with intervals and adds the own-answer control.
Removing the attention from A's label positions to A's own earlier answers does not reduce the effect of B's rule in any model and increases it in seven of the eight, which shows that the reduction from removing the cross-source path is not a general consequence of disturbing the label positions.
Table~\ref{tab:app-op-full} gives the same quantities when the query reads both sources.
Removing the cross-source path still reduces B's effect in all models.
Restoring only the path, however, changes B's effect by different amounts and in different directions, because the query then also reads B's own states, and the path changes how A's states combine with them.

\begin{table*}[t]
\centering\small
\adjustbox{max width=\textwidth}{\begin{tabular}{@{}lcccc@{}}
\toprule
 & Effect & Reduction, cross-source path removed & Reduction, own-answer path removed & Effect with only the path \\
\midrule
Qwen3-8B & 1.14\ci{0.84}{1.47} & 0.55\ci{0.27}{0.89} & $-$0.24\ci{$-$0.44}{$-$0.04} & 0.73\ci{0.50}{0.97} \\
Qwen3-14B & 1.63\ci{1.26}{2.02} & 0.56\ci{0.33}{0.82} & $-$0.68\ci{$-$0.94}{$-$0.42} & 0.56\ci{0.34}{0.82} \\
Qwen3-32B & 1.71\ci{1.34}{2.07} & 0.89\ci{0.64}{1.15} & $-$0.58\ci{$-$0.85}{$-$0.30} & 0.39\ci{0.16}{0.64} \\
Mistral-7B & 0.74\ci{0.57}{0.91} & 0.52\ci{0.40}{0.64} & $-$0.12\ci{$-$0.23}{$-$0.00} & 0.32\ci{0.23}{0.42} \\
Llama-3.1-8B & 0.94\ci{0.77}{1.10} & 0.55\ci{0.42}{0.69} & $-$0.55\ci{$-$0.67}{$-$0.42} & 0.48\ci{0.32}{0.64} \\
Llama-3.1-70B & 0.98\ci{0.80}{1.15} & 0.59\ci{0.47}{0.73} & $-$0.47\ci{$-$0.62}{$-$0.33} & 0.40\ci{0.25}{0.58} \\
Gemma-2-2B & 0.20\ci{0.14}{0.26} & 0.19\ci{0.14}{0.24} & 0.00\ci{$-$0.04}{0.05} & 0.12\ci{0.09}{0.17} \\
Gemma-2-9B & 0.79\ci{0.64}{0.95} & 0.50\ci{0.38}{0.63} & $-$0.18\ci{$-$0.28}{$-$0.08} & 0.30\ci{0.22}{0.38} \\
\bottomrule
\end{tabular}}
\caption{Native operation with A-only reading (controlled reviews, shared words; $\Delta$ in nats, 95\% intervals). A negative reduction is an increase.}
\label{tab:app-op-gate}
\end{table*}

\begin{table*}[t]
\centering\small
\adjustbox{max width=\textwidth}{\begin{tabular}{@{}lcccc@{}}
\toprule
 & Effect & Reduction, cross-source path removed & Reduction, own-answer path removed & Change when only the path is restored \\
\midrule
Qwen3-8B & 3.06\ci{2.59}{3.56} & 0.82\ci{0.55}{1.13} & 0.51\ci{0.17}{0.88} & $-$0.40\ci{$-$0.68}{$-$0.13} \\
Qwen3-14B & 2.86\ci{2.56}{3.15} & 0.66\ci{0.48}{0.86} & $-$0.10\ci{$-$0.27}{0.07} & 0.02\ci{$-$0.11}{0.14} \\
Qwen3-32B & 2.97\ci{2.71}{3.23} & 0.99\ci{0.73}{1.25} & $-$0.19\ci{$-$0.36}{$-$0.03} & $-$0.27\ci{$-$0.42}{$-$0.14} \\
Mistral-7B & 1.51\ci{1.25}{1.76} & 0.53\ci{0.44}{0.61} & 0.03\ci{$-$0.05}{0.12} & 0.07\ci{0.03}{0.12} \\
Llama-3.1-8B & 2.32\ci{2.19}{2.45} & 0.40\ci{0.26}{0.55} & $-$0.02\ci{$-$0.14}{0.11} & $-$0.12\ci{$-$0.17}{$-$0.06} \\
Llama-3.1-70B & 2.00\ci{1.84}{2.14} & 0.92\ci{0.75}{1.09} & $-$0.36\ci{$-$0.51}{$-$0.21} & $-$0.25\ci{$-$0.40}{$-$0.11} \\
Gemma-2-2B & 0.56\ci{0.45}{0.67} & 0.17\ci{0.12}{0.21} & 0.18\ci{0.13}{0.23} & 0.01\ci{$-$0.02}{0.04} \\
Gemma-2-9B & 1.78\ci{1.64}{1.93} & 0.62\ci{0.49}{0.74} & $-$0.12\ci{$-$0.20}{$-$0.02} & 0.12\ci{0.07}{0.17} \\
\bottomrule
\end{tabular}}
\caption{Native operation when the query reads both sources. Last column: effect with only the path minus effect with all attention from A to B blocked.}
\label{tab:app-op-full}
\end{table*}

\subsection{Association content}
\label{app:association}

Table~\ref{tab:app-assoc} reports how much more a reversal of B's association changes A's predictions than a matched exchange within classes.
In the full native prompt the excess is large, as expected, since the query also reads B's demonstrations.
Patching only A's label states, or only the answer messages they receive, transfers a smaller but reliable part of it in every model.
The signed effect of the answer messages differs in sign between families.
On controlled reviews with A-only reading, the excess for answer messages is 0.62 (0.45--0.81) nats for Qwen3-8B and 0.40 (0.31--0.50) for Mistral-7B, and values alone carry a substantial part of it.

\begin{table*}[t]
\centering\small
\adjustbox{max width=\textwidth}{\begin{tabular}{@{}lcccc@{}}
\toprule
 & Full prompt & A's label states patched & Answer messages patched & Answer messages, signed \\
\midrule
Qwen3-8B & 4.66\ci{3.88}{5.46} & 0.58\ci{0.29}{0.97} & 0.49\ci{0.28}{0.76} & 0.33\ci{0.07}{0.65} \\
Qwen3-14B & 3.76\ci{3.13}{4.40} & 0.31\ci{0.18}{0.46} & 0.21\ci{0.12}{0.31} & 0.25\ci{0.15}{0.35} \\
Qwen3-32B & 5.55\ci{5.00}{6.08} & 0.43\ci{0.19}{0.69} & 0.18\ci{0.10}{0.28} & 0.12\ci{$-$0.02}{0.25} \\
Mistral-7B & 2.55\ci{2.09}{2.98} & 0.12\ci{$-$0.00}{0.24} & 0.13\ci{0.06}{0.21} & 0.19\ci{0.12}{0.27} \\
Llama-3.1-8B & 3.06\ci{2.88}{3.24} & 0.36\ci{0.25}{0.47} & 0.18\ci{0.13}{0.24} & $-$0.11\ci{$-$0.19}{$-$0.02} \\
Llama-3.1-70B & 4.08\ci{3.75}{4.40} & 1.14\ci{0.88}{1.40} & 0.14\ci{0.09}{0.21} & $-$0.17\ci{$-$0.30}{$-$0.05} \\
Gemma-2-2B & 1.58\ci{1.32}{1.85} & 0.09\ci{0.04}{0.14} & 0.03\ci{0.01}{0.05} & 0.04\ci{0.02}{0.06} \\
Gemma-2-9B & 2.70\ci{2.40}{2.98} & 0.38\ci{0.28}{0.47} & 0.28\ci{0.21}{0.36} & 0.29\ci{0.19}{0.38} \\
\bottomrule
\end{tabular}}
\caption{Excess effect (nats) of reversing B's association over exchanging comments within classes, with B's label words and positions fixed (SST-5).
The first three columns compare absolute effects; the last column compares signed effects oriented by A's correct answer.}
\label{tab:app-assoc}
\end{table*}

\section{Additional results for Section~\ref{sec:consequences}}
\label{app:policies}

\paragraph{SST-5.}
Tables~\ref{tab:app-pol-acc}--\ref{tab:app-pol-other} report all six combinations of formation and reading for shared label words, the per-source and per-world changes under selective blocking, and the breakdown of complete isolation.
Table~\ref{tab:app-sep} reports separate label words.
For shared words, scoring the full vocabulary and scoring only the two label words give identical accuracies.

\begin{table*}[t]
\centering\small
\adjustbox{max width=\textwidth}{\begin{tabular}{@{}lcccccc@{}}
\toprule
 & & & & \multicolumn{3}{c}{A-only reading combined with} \\
\cmidrule(l){5-7}
 & Native & Selective blocking & Complete isolation & -- & Selective blocking & Complete isolation \\
\midrule
Qwen3-8B & 84.9\ci{82.6}{87.0} & 92.2\ci{90.0}{94.1} & 75.0\ci{74.0}{76.1} & 84.5\ci{81.7}{87.2} & 93.8\ci{91.4}{96.1} & 94.3\ci{92.1}{96.3} \\
Qwen3-14B & 89.9\ci{88.0}{91.9} & 97.4\ci{96.1}{98.4} & 75.0\ci{73.8}{76.2} & 93.8\ci{91.8}{95.6} & 97.3\ci{95.6}{98.6} & 98.0\ci{96.7}{99.2} \\
Qwen3-32B & 88.0\ci{86.2}{89.7} & 95.7\ci{93.6}{97.4} & 75.3\ci{74.1}{76.3} & 93.8\ci{92.3}{95.4} & 96.7\ci{95.0}{98.1} & 97.9\ci{96.9}{98.9} \\
Mistral-7B & 88.8\ci{86.3}{91.2} & 94.1\ci{91.9}{96.2} & 73.5\ci{71.6}{75.3} & 94.7\ci{92.7}{96.7} & 96.4\ci{94.3}{98.1} & 93.2\ci{90.3}{95.8} \\
Llama-3.1-8B & 81.2\ci{79.0}{83.6} & 90.7\ci{88.5}{92.9} & 75.2\ci{74.7}{75.7} & 97.9\ci{96.9}{98.9} & 99.1\ci{98.3}{99.8} & 99.1\ci{97.9}{100.0} \\
Llama-3.1-70B & 88.5\ci{85.7}{91.1} & 98.9\ci{97.9}{99.7} & 75.9\ci{75.2}{76.7} & 95.8\ci{94.0}{97.5} & 99.1\ci{98.2}{99.8} & 99.2\ci{98.3}{99.9} \\
Gemma-2-2B & 85.3\ci{83.1}{87.4} & 87.8\ci{85.5}{89.9} & 74.6\ci{73.1}{76.0} & 95.4\ci{93.8}{96.9} & 96.0\ci{94.4}{97.5} & 93.1\ci{90.4}{95.5} \\
Gemma-2-9B & 89.9\ci{87.8}{92.1} & 97.7\ci{96.4}{98.7} & 75.1\ci{74.0}{76.2} & 98.6\ci{97.5}{99.6} & 99.1\ci{98.3}{99.8} & 99.1\ci{98.1}{99.8} \\
\bottomrule
\end{tabular}}
\caption{Accuracy (\%) on SST-5 with shared label words for all combinations of formation and reading.}
\label{tab:app-pol-acc}
\end{table*}

\begin{table*}[t]
\centering\small
\adjustbox{max width=\textwidth}{\begin{tabular}{@{}lccccc@{}}
\toprule
 & Both sources & Source A & Source B & Opposite conventions & Same convention \\
\midrule
Qwen3-8B & 7.3\ci{5.4}{9.3} & 4.5\ci{1.6}{7.0} & 10.2\ci{6.1}{14.3} & 15.2\ci{11.9}{18.8} & $-$0.6\ci{$-$2.1}{1.0} \\
Qwen3-14B & 7.4\ci{5.6}{9.4} & 4.9\ci{2.1}{8.2} & 10.0\ci{6.1}{14.1} & 15.2\ci{11.5}{19.1} & $-$0.4\ci{$-$1.4}{0.6} \\
Qwen3-32B & 7.7\ci{5.8}{9.6} & 7.4\ci{4.3}{10.7} & 8.0\ci{5.1}{10.9} & 15.8\ci{12.3}{19.3} & $-$0.4\ci{$-$1.4}{0.4} \\
Mistral-7B & 5.4\ci{2.9}{7.7} & 4.5\ci{1.0}{8.2} & 6.2\ci{3.3}{9.4} & 12.1\ci{8.2}{16.2} & $-$1.4\ci{$-$3.7}{0.2} \\
Llama-3.1-8B & 9.5\ci{7.5}{11.5} & 7.4\ci{4.7}{10.2} & 11.5\ci{8.2}{14.6} & 19.1\ci{15.0}{23.2} & $-$0.2\ci{$-$0.6}{0.0} \\
Llama-3.1-70B & 10.4\ci{7.9}{13.1} & 9.6\ci{5.9}{13.9} & 11.3\ci{6.8}{16.4} & 20.9\ci{15.8}{26.2} & 0.0\ci{0.0}{0.0} \\
Gemma-2-2B & 2.5\ci{0.8}{4.3} & 2.5\ci{0.0}{5.3} & 2.5\ci{0.2}{5.1} & 5.9\ci{2.5}{9.2} & $-$0.8\ci{$-$2.0}{0.2} \\
Gemma-2-9B & 7.7\ci{5.5}{10.2} & 9.0\ci{5.3}{13.1} & 6.4\ci{3.5}{9.8} & 15.4\ci{10.9}{20.3} & 0.0\ci{0.0}{0.0} \\
\bottomrule
\end{tabular}}
\caption{Change in accuracy (points) from selective blocking, by requested source and by convention world.}
\label{tab:app-pol-delta}
\end{table*}

\begin{table*}[t]
\centering\small
\adjustbox{max width=\textwidth}{\begin{tabular}{@{}lccccc@{}}
\toprule
 & \multicolumn{2}{c}{Change vs.\ native (points)} & \multicolumn{2}{c}{Complete isolation (\%)} & Selective blocking (\%) \\
\cmidrule(lr){2-3}\cmidrule(lr){4-5}\cmidrule(l){6-6}
 & Complete isolation & A-only reading & Opposite & Same & Opposite \\
\midrule
Qwen3-8B & $-$9.9\ci{$-$12.1}{$-$7.6} & $-$0.4\ci{$-$3.1}{2.4} & 51.4\ci{49.6}{53.3} & 98.6\ci{97.3}{99.8} & 87.1\ci{83.0}{90.8} \\
Qwen3-14B & $-$14.9\ci{$-$17.4}{$-$12.5} & 3.8\ci{1.3}{6.2} & 51.2\ci{49.4}{53.1} & 98.8\ci{97.7}{99.8} & 96.7\ci{94.9}{98.2} \\
Qwen3-32B & $-$12.7\ci{$-$14.7}{$-$10.7} & 5.9\ci{4.2}{7.5} & 51.6\ci{49.8}{53.3} & 99.0\ci{97.9}{100.0} & 93.4\ci{90.6}{95.7} \\
Mistral-7B & $-$15.2\ci{$-$17.9}{$-$12.6} & 6.0\ci{3.2}{8.6} & 52.5\ci{51.0}{54.3} & 94.5\ci{90.8}{97.7} & 90.4\ci{86.9}{93.6} \\
Llama-3.1-8B & $-$6.1\ci{$-$8.4}{$-$3.9} & 16.7\ci{14.4}{19.0} & 51.0\ci{50.0}{52.0} & 99.4\ci{98.4}{100.0} & 82.4\ci{78.3}{86.3} \\
Llama-3.1-70B & $-$12.6\ci{$-$15.2}{$-$10.0} & 7.3\ci{3.8}{10.8} & 52.1\ci{50.6}{53.7} & 99.6\ci{98.8}{100.0} & 98.2\ci{96.3}{99.6} \\
Gemma-2-2B & $-$10.6\ci{$-$12.8}{$-$8.5} & 10.2\ci{8.0}{12.3} & 52.7\ci{51.2}{54.3} & 96.5\ci{94.1}{98.4} & 79.1\ci{75.4}{82.6} \\
Gemma-2-9B & $-$14.8\ci{$-$17.2}{$-$12.5} & 8.7\ci{6.5}{10.9} & 51.8\ci{50.2}{53.3} & 98.4\ci{96.9}{99.6} & 96.1\ci{94.1}{97.9} \\
\bottomrule
\end{tabular}}
\caption{Complete isolation and A-only reading on SST-5 with shared label words.}
\label{tab:app-pol-other}
\end{table*}

\begin{table*}[t]
\centering\small
\adjustbox{max width=\textwidth}{\begin{tabular}{@{}lccccc@{}}
\toprule
 & \multicolumn{2}{c}{Native} & \multicolumn{3}{c}{Complete isolation} \\
\cmidrule(lr){2-3}\cmidrule(l){4-6}
 & Own two words & Full vocabulary & Own two words & Full vocabulary & Other source's words \\
\midrule
Qwen3-8B & 94.2\ci{91.8}{96.4} & 92.1\ci{89.6}{94.4} & 94.3\ci{92.1}{96.5} & 51.5\ci{49.9}{53.1} & 46.9\ci{45.2}{48.4} \\
Qwen3-14B & 95.9\ci{94.5}{97.3} & 95.8\ci{94.3}{97.2} & 96.7\ci{95.0}{98.1} & 52.8\ci{50.4}{55.6} & 46.1\ci{43.6}{48.3} \\
Qwen3-32B & 93.3\ci{91.0}{95.2} & 93.3\ci{91.0}{95.2} & 95.3\ci{93.6}{97.0} & 52.6\ci{50.5}{55.1} & 46.3\ci{43.8}{48.5} \\
Mistral-7B & 98.0\ci{96.6}{99.1} & 96.0\ci{94.3}{97.6} & 95.2\ci{92.9}{97.3} & 53.7\ci{52.1}{55.4} & 44.6\ci{42.2}{46.8} \\
Llama-3.1-8B & 97.9\ci{96.8}{99.0} & 95.4\ci{93.5}{97.2} & 94.8\ci{93.0}{96.5} & 53.8\ci{52.2}{55.6} & 45.1\ci{43.4}{46.7} \\
Llama-3.1-70B & 99.0\ci{98.2}{99.7} & 98.8\ci{98.0}{99.5} & 99.1\ci{98.5}{99.6} & 54.3\ci{52.1}{56.8} & 45.3\ci{42.6}{47.6} \\
Gemma-2-2B & 97.7\ci{96.0}{99.0} & 96.3\ci{94.2}{98.1} & 93.9\ci{91.3}{96.4} & 56.2\ci{54.0}{58.8} & 42.1\ci{39.5}{44.5} \\
Gemma-2-9B & 98.5\ci{97.3}{99.5} & 98.5\ci{97.3}{99.5} & 97.3\ci{95.4}{98.7} & 52.3\ci{51.3}{53.5} & 46.9\ci{45.6}{48.0} \\
\bottomrule
\end{tabular}}
\caption{Separate label words on SST-5 (\%). Other source's words: share of queries answered with one of the other source's label words.}
\label{tab:app-sep}
\end{table*}

\paragraph{Instruction.}
The instruction condition adds the sentence \textit{Use only the examples of the requested annotator to infer and apply that annotator's labeling rule.} after the header and leaves formation and reading unchanged.
Its accuracy was recorded for every condition before analysis, and the aggregate over sources and worlds and its paired intervals were computed afterwards.
Relative to the native prompt it changes accuracy by $-0.6$ to 6.2 points, with intervals that include zero in Mistral-7B and both Gemma models, and selective blocking exceeds it by 2.1 to 8.3 points, with an interval that includes zero only in Qwen3-32B.

\paragraph{Two-aspect reviews.}
Table~\ref{tab:app-dual} reports the same policies on the controlled two-aspect reviews, averaged over B's four criterion--convention worlds.
Selective blocking improves accuracy in all four models, mainly on queries for which the two sources' correct labels disagree, and reduces it slightly on queries where they agree.
It outperforms complete isolation in every model.

\begin{table*}[t]
\centering\small
\setlength{\tabcolsep}{3pt}
\adjustbox{max width=\textwidth}{\begin{tabular}{@{}lcccccc@{}}
\toprule
 & & & & \multicolumn{3}{c}{Selective blocking, change (points)} \\
\cmidrule(l){5-7}
 & Native (\%) & Selective (\%) & Complete (\%) & Labels agree & Labels disagree & vs.\ complete \\
\midrule
Qwen3-8B & 71.6\ci{69.4}{73.4} & 74.5\ci{72.7}{76.2} & 62.6\ci{61.6}{63.7} & $-$2.3\ci{$-$4.0}{$-$0.8} & 8.2\ci{5.9}{10.5} & 11.9\ci{10.3}{13.5} \\
Mistral-7B & 69.1\ci{67.6}{70.7} & 72.6\ci{70.3}{74.9} & 62.7\ci{61.0}{64.6} & $-$2.0\ci{$-$5.0}{0.9} & 8.8\ci{6.2}{11.6} & 9.8\ci{6.7}{13.0} \\
Llama-3.1-8B & 73.8\ci{72.2}{75.4} & 81.2\ci{79.1}{83.3} & 68.6\ci{66.8}{70.3} & $-$1.9\ci{$-$4.3}{0.4} & 16.6\ci{13.9}{19.4} & 12.7\ci{10.4}{15.0} \\
Qwen3-14B & 78.1\ci{75.7}{80.8} & 80.9\ci{78.9}{82.9} & 67.6\ci{66.0}{69.2} & $-$3.6\ci{$-$5.9}{$-$1.6} & 9.2\ci{6.2}{12.3} & 13.3\ci{11.3}{15.4} \\
\bottomrule
\end{tabular}}
\caption{Controlled two-aspect reviews (shared words, both sources read by the query). With A-only reading added, accuracies are 73.8, 72.0, 86.8 and 83.3\% for selective blocking and 70.5, 70.9, 85.9 and 84.2\% for A-only reading alone.}
\label{tab:app-dual}
\end{table*}

\section{Shared information before private demonstrations}
\label{app:shared}

All experiments in this section block attention between the two sources' demonstrations at every layer, so the sources share only what is placed before both.
Public material is inserted between the header and the first demonstration, and the header precedes it, so that no other token can relay it when the demonstrations are blocked from reading it.
Accuracy is scored on the full vocabulary, with separate label words unless stated otherwise.

\paragraph{Source names.}
A public list of the two names, without label words, helps only Qwen3-8B when demonstrations can read it (4.6 points over a list of unrelated names, interval 2.7--6.6), changes Mistral-7B's accuracy by $-1.1$ ($-2.1$ to $-0.2$) and Llama-3.1-8B's by $-0.7$ ($-2.0$ to $0.5$).
Read only by the query, the list changes accuracy by less than half a point.

\begin{figure}[!ht]
\centering
\includegraphics[width=\columnwidth]{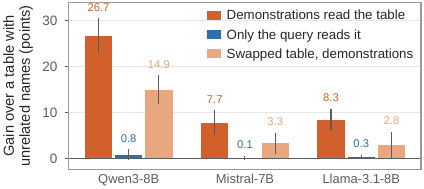}
\caption{A public table listing each source's label words (e.g., \texttt{Alex: no, yes; Sam: pass, flag}) helps when the demonstrations can read it during formation and not when only the query can read it.
Private cross-source attention is blocked throughout. Error bars: 95\% bootstrap intervals.}
\label{fig:schema}
\end{figure}

\paragraph{Word-set table.}
Figure~\ref{fig:schema} shows the gains from a public table that lists each source's label words, and Table~\ref{tab:app-schema} gives them with intervals.

A table that assigns each source the other's word set also improves accuracy over the unrelated table when demonstrations read it, by 14.9 and 3.3 points in Qwen3-8B and Mistral-7B (2.8 in Llama-3.1-8B, interval including zero), and reduces answers in the other source's words, by 18.8, 4.8 and 3.2 points, but it helps less than the correct table.
The correct table improves accuracy for B in all three models and for A in Qwen3-8B (29.9 points), while the gains for A in Mistral-7B (4.5, $-0.2$ to $9.4$) and Llama-3.1-8B (0.2, $-5.3$ to $5.7$) are uncertain.
In Qwen3-8B the table slightly lowers accuracy restricted to each source's own words (by 3.8 points), so the gain in full-vocabulary accuracy comes with a small cost within the label space.

\begin{table*}[t]
\centering\small
\adjustbox{max width=\textwidth}{\begin{tabular}{@{}lcccc@{}}
\toprule
 & Correct table, formation & Correct table, query & Swapped table, formation & Correct minus swapped, formation \\
\midrule
Qwen3-8B & 26.7\ci{23.0}{30.5} & 0.8\ci{$-$0.3}{2.0} & 14.9\ci{11.7}{18.1} & 11.7\ci{7.9}{15.7} \\
Mistral-7B & 7.7\ci{5.1}{10.4} & 0.1\ci{$-$0.3}{0.5} & 3.3\ci{1.0}{5.6} & 4.4\ci{2.1}{6.7} \\
Llama-3.1-8B & 8.3\ci{6.1}{10.8} & 0.3\ci{$-$0.2}{0.8} & 2.8\ci{$-$0.1}{5.8} & 5.5\ci{2.4}{8.6} \\
\bottomrule
\end{tabular}}
\caption{Gains in full-vocabulary accuracy (points) from a public word-set table, with 95\% intervals. The first three columns are relative to a table with unrelated names; the last compares the correct with the swapped table, so it equals the first minus the third column. Formation: only demonstrations can read the table; query: only the query can read it.}
\label{tab:app-schema}
\end{table*}

\paragraph{Common background.}
We encode the prompt twice, with the two rows of the correct table in either order, so that both encodings contain the same public facts and the same private demonstrations at the same positions.
We then combine A's and B's cached states from the same encoding (orders 00 and 11) or from different encodings (01 and 10), and compare the average of the coherent combinations with the average of the mixed ones, which cancels any difference in the quality of the individual caches.
The query cannot read the table.
Table~\ref{tab:app-coherent} reports the results.
With separate words, coherent combinations improve full-vocabulary accuracy by 23.5, 9.1, 6.5 and 21.4 points in Qwen3-8B, Mistral-7B, Llama-3.1-8B and Qwen3-14B (Table~\ref{tab:app-coherent}). An earlier run with separate words only, on other prompts, gave 23.5, 10.4 and 5.4 points for the first three models and showed that the gain comes almost entirely from fewer answers in the other source's words, while accuracy within each source's own words changes by about one point or less.
With shared words and opposite conventions, where the words cannot identify a source, coherent combinations still help (Table~\ref{tab:app-coherent}), and they increase the margin between the answers for the two requested sources by 0.63, 0.13, 0.03 and 0.50 nats, while a shift common to both requests stays near zero.
Joint accuracy nevertheless remains far below each source's accuracy when read alone (Table~\ref{tab:app-joint}).
When B differs from A in the aspect it judges rather than in its convention, coherent combinations help less: 2.9 points (0.6--5.5) for Qwen3-14B and intervals that include or touch zero for the other three models.

\begin{table}[!ht]
\centering\small
\setlength{\tabcolsep}{2.5pt}
\adjustbox{max width=\columnwidth}{\begin{tabular}{@{}lccc@{}}
\toprule
 & Shared, opposite & Shared, all & Separate, all \\
\midrule
Qwen3-8B & 8.9\ci{6.6}{11.1} & 4.6\ci{3.5}{5.7} & 23.5\ci{21.3}{25.7} \\
Mistral-7B & 5.9\ci{4.1}{7.7} & 3.0\ci{2.1}{3.9} & 9.1\ci{6.8}{11.4} \\
Llama-3.1-8B & 0.8\ci{0.1}{1.6} & 0.4\ci{0.1}{0.8} & 6.5\ci{4.9}{8.1} \\
Qwen3-14B & 9.4\ci{7.3}{11.5} & 4.6\ci{3.6}{5.8} & 21.4\ci{18.8}{24.0} \\
\bottomrule
\end{tabular}}
\caption{Coherent minus mixed combinations of independently encoded caches (points). Shared, opposite: shared words with conflicting conventions; all: both convention worlds.}
\label{tab:app-coherent}
\end{table}

\begin{table}[!ht]
\centering\small
\setlength{\tabcolsep}{3pt}
\adjustbox{max width=\columnwidth}{\begin{tabular}{@{}lcc@{}}
\toprule
 & Both sources read & Own source only \\
\midrule
Qwen3-8B & 63.9 / 64.8 & 90.8 / 91.4 \\
Mistral-7B & 59.2 / 56.3 & 96.9 / 96.1 \\
Llama-3.1-8B & 53.5 / 52.9 & 98.1 / 97.9 \\
Qwen3-14B & 63.1 / 60.6 & 97.5 / 97.9 \\
\bottomrule
\end{tabular}}
\caption{Accuracy (\%) of the coherent combinations 00 / 11 with shared words and conflicting conventions.}
\label{tab:app-joint}
\end{table}

\section{Which cross-source edges separate the rules}
\label{app:edges}

This experiment uses new SST-5 prompts (development seed 132001, confirmation seed 132101) with the same token stream as the main SST-5 experiments.
Each demonstration is divided into its comment (\texttt{Comment: ...}), its name (\texttt{Annotator: name}), the cue \texttt{Label:} and its answer tokens, using character offsets of the tokenized block.
Starting from complete isolation, one type of the other source's tokens is made visible again to every token of a source during formation: its names, its comments or its answers.
A further policy blocks only the other source's answers as senders for all tokens of a source.
Qwen3-32B and Llama-3.1-70B were run on the 32 confirmation prompts only, with the shared and separate namespaces, the first six policies and the two convention worlds; their analyses were fixed on the development runs of the smaller models.
The label-word role swap uses \lw{pass}/\lw{flag} for both sources, or \lw{pass}/\lw{flag} for A and \lw{no}/\lw{yes} for B.
The layer-band analysis applies selective blocking only in one quarter of the layers.
Attention mass is the attention weight, averaged over heads, that A's label positions place on each type of earlier token in the native prompt, summed over the tokens of that type and averaged over layers.

Table~\ref{tab:app-edges} reports the edge types for all eight models.
Reopening the other source's names restores most of the separation in every model, and reopening its comments or answers restores little.
Blocking only the other source's answers as senders, which keeps attention to its names and comments, leaves accuracy under conflicting conventions at 68--92\% and full-vocabulary accuracy with separate words at 87--98\% in the six models where it was run.
Table~\ref{tab:app-swap} shows that the cross-source effect follows whether the two sources share label words, whichever pair they share.
Table~\ref{tab:app-bands} localizes the answer-to-label path: blocking it in the second quarter of the layers accounts for most of its effect, and blocking it in the last quarter has none.
Table~\ref{tab:app-attention} shows that A's label positions place more attention on B's answers when the sources share label words, in every model.

\begin{table*}[t]
\centering\small
\adjustbox{max width=\textwidth}{\begin{tabular}{@{}lcccccccccc@{}}
\toprule
 & \multicolumn{5}{c}{Shared words, conflicting conventions (\%)} & \multicolumn{5}{c}{Separate words, full vocabulary (\%)} \\
\cmidrule(lr){2-6}\cmidrule(l){7-11}
 & Native & Isolated & + names & + comments & + answers & Native & Isolated & + names & + comments & + answers \\
\midrule
Qwen3-8B & 72.1\ci{68.6}{75.6} & 51.0\ci{49.2}{52.9} & 73.2\ci{69.9}{76.8} & 54.9\ci{52.3}{57.4} & 51.8\ci{50.4}{53.3} & 93.5\ci{91.4}{95.4} & 52.0\ci{50.0}{54.0} & 82.0\ci{79.0}{85.0} & 54.4\ci{52.0}{56.9} & 54.5\ci{51.8}{57.4} \\
Qwen3-14B & 85.9\ci{83.0}{88.9} & 49.4\ci{48.0}{51.2} & 78.1\ci{73.2}{83.0} & 52.0\ci{50.0}{54.1} & 54.1\ci{51.2}{57.2} & 95.8\ci{93.4}{97.7} & 52.1\ci{50.3}{53.9} & 93.0\ci{90.6}{95.1} & 55.7\ci{53.2}{58.6} & 57.2\ci{53.5}{61.3} \\
Qwen3-32B & 72.5\ci{68.8}{76.0} & 52.5\ci{50.2}{55.1} & 80.3\ci{76.2}{84.2} & 56.6\ci{53.3}{60.2} & 52.7\ci{50.0}{55.9} & 92.7\ci{90.6}{94.5} & 50.2\ci{48.0}{52.3} & 88.4\ci{85.9}{90.7} & 58.4\ci{54.6}{62.4} & 60.6\ci{56.6}{64.7} \\
Mistral-7B & 71.3\ci{66.8}{76.0} & 52.1\ci{50.8}{53.5} & 70.9\ci{65.6}{76.2} & 51.6\ci{49.8}{53.3} & 53.3\ci{51.8}{55.1} & 95.0\ci{93.4}{96.6} & 52.4\ci{50.2}{54.6} & 86.6\ci{81.7}{91.2} & 51.7\ci{50.1}{53.2} & 61.1\ci{58.5}{63.9} \\
Llama-3.1-8B & 58.8\ci{56.6}{61.1} & 51.2\ci{49.6}{52.7} & 69.5\ci{66.0}{73.2} & 54.3\ci{52.3}{56.4} & 52.5\ci{50.8}{54.7} & 95.6\ci{94.1}{96.9} & 53.9\ci{52.0}{55.9} & 82.3\ci{78.8}{85.6} & 60.0\ci{57.4}{62.7} & 53.9\ci{52.2}{55.6} \\
Llama-3.1-70B & 71.1\ci{66.2}{76.0} & 52.5\ci{50.6}{54.3} & 87.9\ci{83.2}{92.2} & 55.1\ci{52.9}{57.2} & 53.9\ci{51.6}{56.4} & 99.2\ci{98.7}{99.6} & 56.3\ci{53.3}{59.7} & 95.8\ci{93.4}{97.9} & 61.6\ci{57.6}{65.9} & 55.1\ci{52.5}{58.0} \\
Gemma-2-2B & 72.7\ci{68.9}{76.8} & 51.6\ci{50.4}{52.9} & 67.2\ci{63.7}{70.7} & 52.7\ci{51.4}{54.1} & 54.5\ci{52.3}{56.8} & 96.7\ci{95.1}{98.1} & 55.5\ci{53.8}{57.2} & 86.1\ci{82.3}{89.6} & 58.9\ci{56.1}{61.6} & 59.7\ci{57.2}{62.1} \\
Gemma-2-9B & 79.3\ci{75.0}{83.4} & 52.0\ci{50.6}{53.5} & 84.8\ci{80.3}{89.1} & 54.5\ci{51.8}{57.4} & 53.9\ci{51.6}{56.6} & 97.9\ci{96.7}{99.0} & 51.8\ci{49.9}{54.0} & 95.8\ci{93.8}{97.6} & 54.9\ci{52.3}{57.6} & 57.8\ci{55.2}{60.5} \\
\bottomrule
\end{tabular}}
\caption{Accuracy when complete isolation is relaxed for one type of the other source's tokens (SST-5, query reads both sources).}
\label{tab:app-edges}
\end{table*}

\begin{table*}[t]
\centering\small
\adjustbox{max width=\textwidth}{\begin{tabular}{@{}lcccccc@{}}
\toprule
 & \multicolumn{4}{c}{$\Delta$ with A-only reading (nats)} & \multicolumn{2}{c}{Per-query $|\Delta z|/2$} \\
\cmidrule(lr){2-5}\cmidrule(l){6-7}
A / B words & no,yes / no,yes & no,yes / pass,flag & pass,flag / pass,flag & pass,flag / no,yes & pass,flag / pass,flag & pass,flag / no,yes \\
\midrule
Qwen3-8B & 0.63\ci{0.39}{0.88} & 0.06\ci{$-$0.08}{0.20} & 0.96\ci{0.61}{1.33} & 0.10\ci{$-$0.01}{0.20} & 1.60\ci{1.31}{1.90} & 0.37\ci{0.32}{0.42} \\
Qwen3-14B & 0.86\ci{0.65}{1.09} & $-$0.01\ci{$-$0.10}{0.07} & 1.01\ci{0.76}{1.28} & 0.05\ci{$-$0.02}{0.13} & 1.07\ci{0.83}{1.34} & 0.23\ci{0.19}{0.27} \\
Mistral-7B & 0.52\ci{0.38}{0.68} & $-$0.00\ci{$-$0.07}{0.06} & 0.58\ci{0.43}{0.74} & 0.07\ci{$-$0.01}{0.16} & 0.63\ci{0.50}{0.78} & 0.22\ci{0.17}{0.28} \\
Llama-3.1-8B & 0.61\ci{0.48}{0.73} & 0.01\ci{$-$0.05}{0.07} & 0.50\ci{0.37}{0.65} & 0.04\ci{$-$0.02}{0.09} & 0.55\ci{0.42}{0.68} & 0.18\ci{0.15}{0.22} \\
Gemma-2-2B & 0.18\ci{0.14}{0.23} & 0.08\ci{0.04}{0.12} & 0.39\ci{0.28}{0.50} & 0.05\ci{$-$0.00}{0.10} & 0.45\ci{0.36}{0.55} & 0.15\ci{0.12}{0.18} \\
Gemma-2-9B & 0.70\ci{0.55}{0.85} & 0.04\ci{$-$0.03}{0.11} & 0.72\ci{0.58}{0.87} & 0.07\ci{$-$0.01}{0.15} & 0.72\ci{0.59}{0.87} & 0.20\ci{0.15}{0.25} \\
\bottomrule
\end{tabular}}
\caption{The cross-source effect depends on whether the sources share label words, not on which words they share.}
\label{tab:app-swap}
\end{table*}

\begin{table}[!ht]
\centering\small
\adjustbox{max width=\columnwidth}{\begin{tabular}{@{}lccccc@{}}
\toprule
 & $\Delta$ & L1 & L2 & L3 & L4 \\
\midrule
Qwen3-8B & 0.63\ci{0.39}{0.88} & 0.06\ci{$-$0.09}{0.20} & 0.24\ci{0.13}{0.37} & 0.14\ci{0.08}{0.22} & $-$0.03\ci{$-$0.05}{$-$0.01} \\
Qwen3-14B & 0.86\ci{0.65}{1.09} & 0.16\ci{0.08}{0.26} & 0.38\ci{0.28}{0.48} & 0.13\ci{0.09}{0.17} & 0.01\ci{0.00}{0.01} \\
Mistral-7B & 0.52\ci{0.38}{0.68} & 0.19\ci{0.11}{0.28} & 0.25\ci{0.17}{0.35} & 0.00\ci{$-$0.00}{0.01} & 0.00\ci{$-$0.00}{0.00} \\
Llama-3.1-8B & 0.61\ci{0.48}{0.73} & 0.18\ci{0.11}{0.25} & 0.33\ci{0.26}{0.41} & 0.01\ci{0.00}{0.01} & $-$0.00\ci{$-$0.00}{0.00} \\
Gemma-2-2B & 0.18\ci{0.14}{0.23} & 0.00\ci{$-$0.02}{0.02} & 0.10\ci{0.07}{0.13} & 0.01\ci{0.01}{0.02} & $-$0.01\ci{$-$0.01}{$-$0.00} \\
Gemma-2-9B & 0.70\ci{0.55}{0.85} & $-$0.01\ci{$-$0.06}{0.04} & 0.45\ci{0.34}{0.56} & 0.05\ci{0.03}{0.06} & $-$0.00\ci{$-$0.01}{0.00} \\
\bottomrule
\end{tabular}}
\caption{Reduction of $\Delta$ (A-only reading, shared words) when the answer-to-label path is blocked in one quarter of the layers only (L1: first quarter).}
\label{tab:app-bands}
\end{table}

\begin{table}[!ht]
\centering\small
\adjustbox{max width=\columnwidth}{\begin{tabular}{@{}lccccc@{}}
\toprule
 & \multicolumn{3}{c}{To B's answers} & To B's & To A's \\
\cmidrule(lr){2-4}
 & Shared & Separate & Difference & names & comments \\
\midrule
Qwen3-8B & 6.09 & 4.32 & 1.77\ci{1.55}{2.00} & 1.57 & 13.06 \\
Qwen3-14B & 5.75 & 4.11 & 1.63\ci{1.42}{1.84} & 1.60 & 13.11 \\
Qwen3-32B & 4.51 & 3.39 & 1.12\ci{0.94}{1.30} & 1.30 & 10.01 \\
Mistral-7B & 5.81 & 4.56 & 1.25\ci{0.99}{1.52} & 1.61 & 8.82 \\
Llama-3.1-8B & 4.31 & 3.44 & 0.87\ci{0.71}{1.04} & 1.23 & 11.07 \\
Llama-3.1-70B & 1.87 & 1.59 & 0.29\ci{0.23}{0.35} & 1.07 & 5.76 \\
Gemma-2-2B & 7.90 & 5.64 & 2.26\ci{1.80}{2.73} & 1.61 & 11.96 \\
Gemma-2-9B & 5.70 & 4.27 & 1.43\ci{1.18}{1.69} & 1.61 & 10.72 \\
\bottomrule
\end{tabular}}
\caption{Attention mass (\%) from A's label positions in the native prompt, averaged over heads and layers.}
\label{tab:app-attention}
\end{table}

\section{Criteria versus conventions}
\label{app:criterion}

The two-aspect reviews let a source differ from another in the aspect it judges (its criterion) as well as in its convention.
We ask whether B's criterion reaches A's predictions as a criterion, that is, whether B's food and service criteria change A's response to the two aspects of a query in different ways.
For each of B's criteria $t$ we measure the response $\delta_t(q)$ of A's margin to reversing B's convention, and project it on the food and service sentiment of the query, $f_q,s_q\in\{-1,+1\}$:
\begin{equation*}
M=\begin{pmatrix}
\mathbb E_q[\delta_{\text{food}}f_q] & \mathbb E_q[\delta_{\text{food}}s_q]\\
\mathbb E_q[\delta_{\text{serv}}f_q] & \mathbb E_q[\delta_{\text{serv}}s_q]
\end{pmatrix}.
\end{equation*}
If the two criteria only scaled a common response, the rows of $M$ would be parallel and its determinant zero.
We compute the determinant and its version normalized by the row norms within each prompt and average over prompts.

For Qwen3-14B (Table~\ref{tab:app-crit}), the normalized determinant is 0.41 in the native prompt and 0.19 with A-only reading, so B's criterion shapes how A's predictions respond to the two aspects, not only how strongly.
Transplanting A's label states or the answer messages alone yields much smaller determinants, and the answer-message patch predicts the actual criterion effect at A's label states only partly ($r=0.67$).
The answer-to-label path thus carries B's association but not the full criterion-dependent response, which also depends on other parts of the prompt.
In Qwen3-8B, Mistral-7B and Llama-3.1-8B, B's criterion changes A's responses to both aspects, and in Llama-3.1-8B separating B's label words reduces all four responses without changing their selectivity.

\begin{table*}[t]
\centering\small
\adjustbox{max width=\textwidth}{\begin{tabular}{@{}lccc@{}}
\toprule
Qwen3-14B & Mean interaction & Determinant (nats$^2$) & Normalized determinant \\
\midrule
Native prompt & .343\ci{.265}{.433} & .568\ci{.408}{.751} & .410\ci{.330}{.493} \\
Native prompt, A-only reading & .058\ci{.029}{.089} & .0289\ci{.0032}{.0553} & .190\ci{.073}{.310} \\
A's label states transplanted & $-$.0238\ci{$-$.0478}{$-$.0025} & $-$.0201\ci{$-$.0374}{$-$.0052} & .006\ci{$-$.121}{.140} \\
A's label states transplanted, A-only reading & .038\ci{.012}{.068} & .0074\ci{$-$.0106}{.0271} & .124\ci{.017}{.242} \\
Answer messages patched & .0060\ci{.0029}{.0093} & .00068\ci{.00012}{.00130} & .085\ci{$-$.042}{.214} \\
Answer messages patched, A-only reading & .0126\ci{.0076}{.0188} & .00194\ci{.00031}{.00474} & .072\ci{$-$.040}{.190} \\
\bottomrule
\end{tabular}}
\caption{Criterion-specific responses of A's predictions to B's convention in Qwen3-14B (two-aspect reviews). Mean interaction: average difference in aspect selectivity between B's two criteria.}
\label{tab:app-crit}
\end{table*}

\section{Source cues before the query input}
\label{app:cue}

We also tested whether the tokens that name the requested source before the query comment (\texttt{Annotator: name} followed by \texttt{Comment:}) carry a source-specific criterion.
With the two sources' demonstrations encoded without cross-source attention, we transplanted only the cached states of this cue from prompts in which B's criterion and convention differed, keeping all demonstration states fixed.
In Llama-3.1-8B and Qwen3-14B the transplanted cue did not reproduce B's criterion-specific response (the intervals of both determinants include zero), and preparing the donor cue under native, selectively blocked or completely isolated encoding did not change this.
Qwen3-14B's cue retains small aspect-selective responses, so the cue is not empty, but the source-specific rule is not prepared there before the query comment is read.

\section{Controls added after the core experiments}
\label{app:revision}

All analyses in this section use the 32 confirmation prompts of Appendix~\ref{app:edges} (SST-5, seed 132101) and the six models that leave out Qwen3-32B and Llama-3.1-70B.
Every condition shared with Appendix~\ref{app:edges} reproduces its values to within $2\times10^{-4}$ nats per query.

\subsection{Renormalization and matched edges}
\label{app:renorm}

Removing an edge sets its pre-softmax score to $-\infty$, so the remaining attention of the receiving token is renormalized.
To test whether the effect of blocking the answer-to-label path comes from removing these particular edges or from removing and redistributing a similar amount of attention, we compare selective blocking with three controls, each applied in both directions like selective blocking.
\emph{Matched count} blocks, for each label position, as many edges as selective blocking does, but to randomly chosen comment tokens of the other source (fixed seed).
\emph{Matched weight} blocks the edges to the other source's comment and cue tokens, in decreasing order of their native attention averaged over heads and layers, until the blocked attention reaches that of the other source's answers or no such tokens remain.
\emph{No renormalization} sets the attention weights of the answer edges to zero after the softmax and leaves the other weights unchanged.
Table~\ref{tab:app-renorm-delta} reports the attention that each control removes and its effect on $\Delta$ under A-only reading, and Table~\ref{tab:app-renorm-acc} the change in accuracy when the query reads both sources.
Matched weight removes a comparable share of attention as selective blocking but leaves $\Delta$ and accuracy nearly unchanged in every model; the difference from selective blocking excludes zero in all six models for both measures.
Without renormalization, $\Delta$ falls as far as with selective blocking; accuracy rises in five models, with intervals excluding zero in three, and falls in Gemma-2-2B.

\begin{table*}[t]
\centering\small
\adjustbox{max width=\textwidth}{\begin{tabular}{@{}lcccccc@{}}
\toprule
 & Removed attention (\%) & \multicolumn{5}{c}{$\Delta$ with A-only reading (nats)} \\
\cmidrule(lr){2-2}\cmidrule(l){3-7}
 & answers / count / weight & Native & Selective blocking & Matched count & Matched weight & No renormalization \\
\midrule
Qwen3-8B & 6.1 / 0.4 / 5.8 & 0.63\ci{0.39}{0.88} & 0.24\ci{0.10}{0.40} & 0.63\ci{0.39}{0.88} & 0.61\ci{0.41}{0.82} & 0.27\ci{0.10}{0.44} \\
Qwen3-14B & 5.7 / 0.4 / 5.7 & 0.86\ci{0.65}{1.09} & 0.28\ci{0.16}{0.42} & 0.85\ci{0.65}{1.08} & 0.73\ci{0.55}{0.93} & 0.27\ci{0.16}{0.39} \\
Mistral-7B & 5.9 / 0.5 / 4.7 & 0.52\ci{0.38}{0.68} & 0.11\ci{0.03}{0.19} & 0.52\ci{0.37}{0.68} & 0.50\ci{0.37}{0.66} & 0.08\ci{0.02}{0.16} \\
Llama-3.1-8B & 4.2 / 0.3 / 4.2 & 0.61\ci{0.48}{0.73} & 0.15\ci{0.08}{0.22} & 0.61\ci{0.48}{0.73} & 0.58\ci{0.46}{0.70} & 0.08\ci{0.02}{0.14} \\
Gemma-2-2B & 8.2 / 0.3 / 5.7 & 0.18\ci{0.14}{0.23} & 0.08\ci{0.04}{0.13} & 0.18\ci{0.14}{0.23} & 0.17\ci{0.12}{0.22} & 0.03\ci{0.00}{0.06} \\
Gemma-2-9B & 5.8 / 0.3 / 5.0 & 0.70\ci{0.55}{0.85} & 0.18\ci{0.10}{0.27} & 0.70\ci{0.55}{0.85} & 0.66\ci{0.52}{0.81} & 0.14\ci{0.06}{0.22} \\
\bottomrule
\end{tabular}}
\caption{Controls for renormalization. Removed attention: share of the native attention of the label positions of both sources that selective blocking, matched count and matched weight remove, averaged over heads and layers. Matched weight falls short of the answers' share where the other source's comment and cue tokens carry less attention.}
\label{tab:app-renorm-delta}
\end{table*}

\begin{table*}[t]
\centering\small
\adjustbox{max width=\textwidth}{\begin{tabular}{@{}lccccc@{}}
\toprule
 & Native (\%) & Selective blocking & Matched count & Matched weight & No renormalization \\
\midrule
Qwen3-8B & 84.5 & +6.9\ci{4.5}{9.2} & \ns{$-$0.1\ci{$-$0.4}{0.2}} & \ns{$-$0.3\ci{$-$1.3}{0.6}} & +10.1\ci{7.7}{12.3} \\
Qwen3-14B & 91.9 & +5.2\ci{3.5}{6.7} & \ns{+0.2\ci{$-$0.2}{0.6}} & \ns{+0.0\ci{$-$0.7}{0.8}} & +5.0\ci{3.3}{6.6} \\
Mistral-7B & 84.8 & +6.5\ci{4.5}{8.8} & \ns{+0.3\ci{0.0}{0.8}} & +1.4\ci{0.5}{2.3} & \ns{+2.1\ci{$-$1.0}{4.9}} \\
Llama-3.1-8B & 78.8 & +10.5\ci{9.0}{12.1} & \ns{$-$0.1\ci{$-$0.3}{0.0}} & \ns{$-$0.1\ci{$-$0.6}{0.4}} & +5.3\ci{3.5}{7.1} \\
Gemma-2-2B & 85.3 & +4.1\ci{2.1}{6.2} & \ns{+0.0\ci{0.0}{0.0}} & \ns{$-$0.3\ci{$-$0.8}{0.2}} & $-$8.0\ci{$-$10.4}{$-$5.6} \\
Gemma-2-9B & 89.3 & +7.2\ci{5.3}{9.2} & \ns{+0.0\ci{0.0}{0.0}} & \ns{$-$0.1\ci{$-$1.1}{0.8}} & \ns{+1.9\ci{$-$0.6}{4.3}} \\
\bottomrule
\end{tabular}}
\caption{Change in accuracy (points) relative to the native prompt, with the query reading both sources and shared label words. Gray: interval includes zero.}
\label{tab:app-renorm-acc}
\end{table*}

\subsection{Names that see only themselves}
\label{app:names}

The state at a name position is formed by attending to everything before it, including the source's earlier demonstrations.
To separate the name tokens from what they have read, we restrict the attention of every name token (the line \texttt{Annotator: name}) to the header and to the name's own tokens, and in a second variant also to the comment of its own demonstration.
On top of this restriction we apply complete isolation and then reopen the other source's names as in Appendix~\ref{app:edges}.
Table~\ref{tab:app-names} reports the gain from reopening the names in each case.
With unrestricted names the gain is 15.6 to 32.8 points with shared words and 28.4 to 44.0 points with separate words; with either restriction it is at most a few points.
The name positions separate the rules only after they have read the source's earlier demonstrations.

\begin{table*}[t]
\centering\small
\adjustbox{max width=\textwidth}{\begin{tabular}{@{}lcccccc@{}}
\toprule
 & \multicolumn{3}{c}{Shared words, conflicting conventions} & \multicolumn{3}{c}{Separate words, full vocabulary} \\
\cmidrule(lr){2-4}\cmidrule(l){5-7}
 & Names as formed & + own comment & Names only & Names as formed & + own comment & Names only \\
\midrule
Qwen3-8B & +22.3\ci{18.6}{26.2} & \ns{+0.8\ci{$-$1.8}{3.5}} & \ns{+1.2\ci{$-$0.8}{3.1}} & +30.1\ci{26.7}{33.4} & \ns{+2.6\ci{0.0}{5.5}} & \ns{$-$0.7\ci{$-$2.9}{1.5}} \\
Qwen3-14B & +28.7\ci{24.2}{33.0} & \ns{+0.6\ci{$-$1.4}{2.5}} & \ns{+0.6\ci{$-$2.0}{3.1}} & +40.9\ci{38.5}{43.3} & \ns{+1.5\ci{$-$0.8}{3.8}} & \ns{+1.2\ci{$-$0.5}{2.9}} \\
Mistral-7B & +18.8\ci{13.9}{23.8} & \ns{+2.3\ci{$-$0.2}{5.1}} & \ns{$-$0.2\ci{$-$1.8}{1.4}} & +34.2\ci{29.9}{38.3} & +4.1\ci{1.4}{6.9} & \ns{+0.0\ci{$-$2.1}{2.1}} \\
Llama-3.1-8B & +18.4\ci{14.5}{22.3} & \ns{+0.6\ci{$-$0.6}{1.8}} & \ns{+2.0\ci{0.0}{3.9}} & +28.4\ci{25.5}{31.2} & \ns{+0.6\ci{$-$1.1}{2.1}} & \ns{+0.6\ci{$-$1.5}{2.6}} \\
Gemma-2-2B & +15.6\ci{12.3}{19.1} & \ns{+0.4\ci{$-$2.3}{3.1}} & \ns{+1.0\ci{$-$1.2}{3.1}} & +30.7\ci{26.8}{34.5} & \ns{+0.4\ci{$-$3.0}{3.8}} & \ns{$-$1.7\ci{$-$4.0}{0.5}} \\
Gemma-2-9B & +32.8\ci{28.3}{37.3} & \ns{$-$0.8\ci{$-$3.3}{1.6}} & \ns{$-$0.4\ci{$-$1.8}{1.0}} & +44.0\ci{41.6}{46.2} & \ns{+1.6\ci{$-$0.4}{3.5}} & \ns{$-$0.4\ci{$-$3.1}{2.3}} \\
\bottomrule
\end{tabular}}
\caption{Gain in accuracy (points) from reopening the other source's names after complete isolation. Names as formed: name tokens attend to all earlier tokens of their source; + own comment: only to the header, themselves and their own demonstration's comment; names only: only to the header and themselves. Gray: interval includes zero.}
\label{tab:app-names}
\end{table*}

\subsection{Grouping demonstrations by source}
\label{app:grouping}

The grouped prompts place each source's eight demonstrations in one block, in their original relative order, with A's block first or B's block first.
With A's block first, $\Delta$ under A-only reading is zero by construction, since A's states are formed before any of B's tokens.
With B's block first, $\Delta$ is about twice as large as with interleaved demonstrations (Table~\ref{tab:app-grouping}).
Averaged over both orders, grouping changes accuracy by $-0.8$ to 3.1 points, less than selective blocking does in the interleaved prompt, and selective blocking applied to the grouped prompts improves them further in five of the six models.

\begin{table*}[t]
\centering\small
\adjustbox{max width=\textwidth}{\begin{tabular}{@{}lcccccccc@{}}
\toprule
 & \multicolumn{2}{c}{$\Delta$, A-only reading (nats)} & \multicolumn{3}{c}{Accuracy, native (\%)} & \multicolumn{3}{c}{Accuracy, selective blocking (\%)} \\
\cmidrule(lr){2-3}\cmidrule(lr){4-6}\cmidrule(l){7-9}
 & Interleaved & B's block first & Interleaved & A first & B first & Interleaved & A first & B first \\
\midrule
Qwen3-8B & 0.63\ci{0.39}{0.88} & 1.23\ci{0.93}{1.55} & 84.5 & 85.9 & 87.8 & 91.4 & 89.3 & 90.5 \\
Qwen3-14B & 0.86\ci{0.65}{1.09} & 1.77\ci{1.48}{2.09} & 91.9 & 95.4 & 94.3 & 97.1 & 97.9 & 97.8 \\
Mistral-7B & 0.52\ci{0.38}{0.68} & 1.04\ci{0.86}{1.21} & 84.8 & 87.4 & 88.0 & 91.3 & 89.6 & 89.6 \\
Llama-3.1-8B & 0.61\ci{0.48}{0.73} & 1.51\ci{1.37}{1.64} & 78.8 & 80.6 & 79.6 & 89.4 & 84.8 & 85.5 \\
Gemma-2-2B & 0.18\ci{0.14}{0.23} & 0.35\ci{0.28}{0.41} & 85.3 & 83.6 & 85.4 & 89.4 & 82.5 & 82.6 \\
Gemma-2-9B & 0.70\ci{0.55}{0.85} & 1.24\ci{1.11}{1.38} & 89.3 & 92.1 & 92.6 & 96.5 & 94.9 & 96.1 \\
\bottomrule
\end{tabular}}
\caption{Grouping each source's demonstrations into one block (SST-5, shared label words).}
\label{tab:app-grouping}
\end{table*}

\subsection{Attention by label word and comment class}
\label{app:attention}

In the native prompts of both convention worlds, we measure the attention that A's label positions place on each earlier answer-word token of B, averaged over heads, layers and tokens, and classify each pair by whether B's answer word is the same as the word at A's label position and whether B's comment has the same sentiment class as A's comment.
In the opposite-convention world the same word goes with the opposite class and in the same-convention world with the same class, so the two worlds together fill the four cells.
Table~\ref{tab:app-att2x2} reports the cells and the main effects.
Sharing the word raises attention 2.8 to 7.3 times more than sharing the class, and both effects exclude zero in every model.

\begin{table*}[t]
\centering\small
\adjustbox{max width=\textwidth}{\begin{tabular}{@{}lccccccc@{}}
\toprule
 & \multicolumn{2}{c}{Same word} & \multicolumn{2}{c}{Different word} & & & \\
\cmidrule(lr){2-3}\cmidrule(lr){4-5}
 & Same class & Other class & Same class & Other class & Word effect & Class effect & Interaction \\
\midrule
Qwen3-8B & 10.08 & 9.26 & 6.03 & 5.49 & 3.91\ci{3.09}{4.84} & 0.68\ci{0.57}{0.82} & 0.27\ci{$-$0.09}{0.64} \\
Qwen3-14B & 8.97 & 8.53 & 5.57 & 5.06 & 3.44\ci{2.72}{4.24} & 0.47\ci{0.40}{0.55} & $-$0.07\ci{$-$0.37}{0.23} \\
Mistral-7B & 7.42 & 6.74 & 5.43 & 4.90 & 1.91\ci{1.37}{2.48} & 0.60\ci{0.52}{0.68} & 0.15\ci{$-$0.16}{0.47} \\
Llama-3.1-8B & 8.32 & 7.47 & 5.78 & 4.81 & 2.60\ci{1.85}{3.42} & 0.91\ci{0.81}{1.02} & $-$0.12\ci{$-$0.43}{0.21} \\
Gemma-2-2B & 14.23 & 12.98 & 7.73 & 7.03 & 6.23\ci{5.24}{7.26} & 0.98\ci{0.86}{1.10} & 0.55\ci{0.22}{0.86} \\
Gemma-2-9B & 10.45 & 9.63 & 6.68 & 5.98 & 3.71\ci{2.83}{4.62} & 0.76\ci{0.66}{0.86} & 0.12\ci{$-$0.16}{0.42} \\
\bottomrule
\end{tabular}}
\caption{Attention ($\times10^{-3}$) from A's label positions to one answer-word token of B. Word effect: mean of the same-word cells minus mean of the different-word cells; class effect likewise for the comment class.}
\label{tab:app-att2x2}
\end{table*}

\section{Additional results for Section~\ref{sec:general}}
\label{app:general}

\paragraph{Real annotators.}
Table~\ref{tab:app-real} reports the separation of the two annotators under each condition, and Table~\ref{tab:app-real-other} the remaining conditions and the accuracies.
Pooling lowers the separation below that of the single-annotator prompt in every model (by 0.33 to 0.93 nats, intervals excluding zero), and complete isolation removes it.
A-only reading raises the separation above the single-annotator level, by 0.54 to 2.05 nats, and adding selective blocking lowers it again by 0.54 to 1.86 nats; both differences exclude zero in every model.
Selective blocking with the query reading both annotators changes the separation by $-0.07$ to $0.15$ nats.
Grouping the two annotators' demonstrations by annotator lowers the separation further than interleaving them.
Accuracy on the comments where the two annotators agree is 1.6 to 8.7 points higher when they are pooled than with one annotator alone.

\begin{table*}[t]
\centering\small
\adjustbox{max width=\textwidth}{\begin{tabular}{@{}lccccc@{}}
\toprule
 & One annotator & Pooled & Pooled, A-only reading & Pooled, selective blocking & Pooled, A-only + selective \\
\midrule
Qwen3-8B & 1.73\ci{1.34}{2.15} & 0.85\ci{0.69}{1.03} & 3.78\ci{3.21}{4.37} & 0.79\ci{0.64}{0.94} & 1.93\ci{1.55}{2.33} \\
Qwen3-14B & 1.83\ci{1.48}{2.18} & 0.90\ci{0.74}{1.07} & 2.76\ci{2.34}{3.17} & 0.90\ci{0.74}{1.06} & 1.63\ci{1.32}{1.94} \\
Mistral-7B & 0.78\ci{0.65}{0.92} & 0.45\ci{0.37}{0.54} & 1.45\ci{1.25}{1.65} & 0.43\ci{0.35}{0.51} & 0.89\ci{0.74}{1.04} \\
Llama-3.1-8B & 0.99\ci{0.84}{1.14} & 0.32\ci{0.26}{0.38} & 1.59\ci{1.36}{1.80} & 0.47\ci{0.39}{0.55} & 1.04\ci{0.88}{1.20} \\
Gemma-2-2B & 0.98\ci{0.78}{1.18} & 0.44\ci{0.36}{0.52} & 2.06\ci{1.77}{2.37} & 0.40\ci{0.32}{0.48} & 1.09\ci{0.87}{1.31} \\
Gemma-2-9B & 0.90\ci{0.73}{1.07} & 0.26\ci{0.22}{0.31} & 1.44\ci{1.25}{1.64} & 0.29\ci{0.24}{0.34} & 0.89\ci{0.73}{1.04} \\
\bottomrule
\end{tabular}}
\caption{Separation of two real annotators on their disputed comments (nats; 252 pairs with at least one disputed query, intervals resample pairs).}
\label{tab:app-real}
\end{table*}

\begin{table*}[t]
\centering\small
\adjustbox{max width=\textwidth}{\begin{tabular}{@{}lcccccccc@{}}
\toprule
 & \multicolumn{3}{c}{Separation (nats)} & \multicolumn{2}{c}{Agreed comments (\%)} & \multicolumn{3}{c}{Disputed comments (\%)} \\
\cmidrule(lr){2-4}\cmidrule(lr){5-6}\cmidrule(l){7-9}
 & Complete isolation & Separate words & Grouped & Alone & Pooled & Alone & Pooled & Pooled, A-only \\
\midrule
Qwen3-8B & 0.06 & 1.96 & 0.48 & 79.1 & 80.7 & 63.7 & 58.7 & 72.1 \\
Qwen3-14B & 0.04 & 1.92 & 0.56 & 70.3 & 72.7 & 58.1 & 57.0 & 67.8 \\
Mistral-7B & 0.03 & 1.10 & 0.21 & 75.6 & 78.3 & 66.2 & 63.7 & 72.1 \\
Llama-3.1-8B & 0.05 & 1.28 & 0.18 & 64.9 & 73.6 & 62.8 & 58.6 & 70.7 \\
Gemma-2-2B & 0.03 & 1.38 & 0.22 & 72.5 & 74.3 & 68.2 & 64.3 & 77.9 \\
Gemma-2-9B & 0.03 & 1.18 & 0.21 & 78.6 & 83.7 & 66.6 & 58.9 & 74.1 \\
\bottomrule
\end{tabular}}
\caption{Real annotators: further conditions and accuracy (two-word decision) on agreed and disputed comments. On disputed comments, a model that gives both annotators the same answer scores 50\%.}
\label{tab:app-real-other}
\end{table*}

\paragraph{Three label classes and three sources.}
Tables~\ref{tab:app-3class} and~\ref{tab:app-3src} report the leak under A-only reading, the effect of selective blocking and the effect of reopening the names after complete isolation.
With three classes the leak is small in nats; $\Delta$ is computed here from probabilities normalized over three label words and is not directly comparable with the binary $\Delta$. Native accuracy is 58.5 to 70.9\% (chance is 33.3\%).
Reopening the names restores accuracy in four models with nine demonstrations per source and in all six with the second format or 18 demonstrations per source.

\begin{table*}[t]
\centering\small
\adjustbox{max width=\textwidth}{\begin{tabular}{@{}lccccccc@{}}
\toprule
 & \multicolumn{3}{c}{$\Delta$, A-only reading (nats)} & \multicolumn{2}{c}{Accuracy (\%, points)} & \multicolumn{2}{c}{Accuracy (\%, points)} \\
\cmidrule(lr){2-4}\cmidrule(lr){5-6}\cmidrule(l){7-8}
 & Shared & Separate & Shared, path blocked & Native & Selective blocking & Complete isolation & + names \\
\midrule
\multicolumn{8}{@{}l}{\textit{Nine per source}} \\
\quad Qwen3-8B & 0.07\ci{0.01}{0.14} & $-$0.01\ci{$-$0.03}{0.00} & $-$0.01\ci{$-$0.02}{0.00} & 62.6 & +6.2\ci{3.4}{8.9} & 60.8 & +2.6\ci{0.8}{4.5} \\
\quad Qwen3-14B & 0.06\ci{0.04}{0.09} & $-$0.00\ci{$-$0.02}{0.01} & 0.00\ci{$-$0.01}{0.02} & 61.7 & +4.2\ci{1.4}{7.1} & 58.5 & +3.2\ci{1.4}{5.1} \\
\quad Mistral-7B & 0.01\ci{$-$0.00}{0.03} & $-$0.01\ci{$-$0.02}{$-$0.00} & $-$0.00\ci{$-$0.01}{0.00} & 62.1 & +4.8\ci{2.9}{6.5} & 57.7 & +4.1\ci{1.8}{6.4} \\
\quad Llama-3.1-8B & 0.05\ci{0.02}{0.07} & $-$0.00\ci{$-$0.01}{0.00} & $-$0.00\ci{$-$0.01}{0.01} & 62.3 & +3.0\ci{0.9}{5.1} & 59.4 & \ns{$-$0.2\ci{$-$2.0}{1.6}} \\
\quad Gemma-2-2B & 0.02\ci{0.01}{0.03} & 0.00\ci{$-$0.00}{0.01} & 0.01\ci{0.00}{0.01} & 58.5 & \ns{+1.9\ci{$-$0.9}{4.4}} & 57.4 & \ns{+1.0\ci{$-$1.0}{3.1}} \\
\quad Gemma-2-9B & 0.04\ci{0.02}{0.05} & 0.00\ci{$-$0.01}{0.01} & 0.01\ci{0.00}{0.02} & 66.0 & +3.1\ci{1.2}{5.0} & 60.2 & +7.0\ci{4.6}{9.4} \\
\multicolumn{8}{@{}l}{\textit{Other prompt format}} \\
\quad Qwen3-8B & $-$0.04\ci{$-$0.11}{0.02} & $-$0.01\ci{$-$0.02}{0.01} & $-$0.02\ci{$-$0.07}{0.01} & 64.1 & +7.5\ci{5.3}{9.6} & 62.4 & +5.1\ci{2.8}{7.6} \\
\quad Qwen3-14B & 0.06\ci{0.03}{0.08} & $-$0.01\ci{$-$0.03}{0.00} & $-$0.01\ci{$-$0.02}{0.01} & 62.4 & +3.8\ci{1.8}{5.8} & 58.3 & +4.8\ci{2.2}{7.5} \\
\quad Mistral-7B & 0.03\ci{0.01}{0.04} & 0.00\ci{$-$0.00}{0.01} & 0.01\ci{$-$0.00}{0.01} & 62.2 & +6.3\ci{3.8}{8.6} & 56.6 & +5.5\ci{2.7}{8.1} \\
\quad Llama-3.1-8B & 0.04\ci{0.02}{0.06} & $-$0.00\ci{$-$0.01}{0.00} & 0.00\ci{$-$0.00}{0.01} & 62.8 & +3.9\ci{2.1}{5.8} & 60.0 & +3.3\ci{1.2}{5.4} \\
\quad Gemma-2-2B & 0.01\ci{$-$0.00}{0.02} & $-$0.00\ci{$-$0.01}{0.00} & $-$0.00\ci{$-$0.01}{0.01} & 60.0 & \ns{+0.2\ci{$-$2.1}{2.5}} & 55.7 & +2.3\ci{0.5}{4.1} \\
\quad Gemma-2-9B & 0.04\ci{0.02}{0.05} & $-$0.00\ci{$-$0.01}{0.00} & 0.01\ci{0.00}{0.01} & 64.5 & +5.8\ci{3.6}{8.1} & 60.6 & +5.6\ci{3.4}{7.9} \\
\multicolumn{8}{@{}l}{\textit{18 per source}} \\
\quad Qwen3-8B & $-$0.02\ci{$-$0.06}{0.02} & 0.02\ci{$-$0.01}{0.05} & $-$0.01\ci{$-$0.03}{0.01} & 64.5 & +5.5\ci{3.5}{7.6} & 62.0 & +4.6\ci{2.9}{6.2} \\
\quad Qwen3-14B & 0.00\ci{$-$0.05}{0.05} & $-$0.01\ci{$-$0.02}{0.01} & $-$0.01\ci{$-$0.03}{0.01} & 63.4 & +5.5\ci{3.3}{7.9} & 61.0 & +4.8\ci{3.0}{6.8} \\
\quad Mistral-7B & 0.01\ci{$-$0.01}{0.02} & $-$0.00\ci{$-$0.01}{0.00} & $-$0.00\ci{$-$0.01}{0.00} & 70.9 & +4.2\ci{2.4}{6.0} & 62.5 & +8.7\ci{6.9}{10.5} \\
\quad Llama-3.1-8B & 0.01\ci{$-$0.00}{0.02} & $-$0.01\ci{$-$0.01}{0.00} & $-$0.01\ci{$-$0.01}{0.00} & 64.6 & +5.0\ci{3.3}{6.7} & 61.7 & +5.3\ci{3.5}{7.0} \\
\quad Gemma-2-2B & 0.02\ci{0.01}{0.02} & $-$0.00\ci{$-$0.01}{0.00} & 0.00\ci{$-$0.01}{0.01} & 65.3 & +3.0\ci{1.0}{5.0} & 59.9 & +5.6\ci{3.9}{7.3} \\
\quad Gemma-2-9B & 0.02\ci{0.01}{0.03} & $-$0.01\ci{$-$0.01}{$-$0.00} & $-$0.00\ci{$-$0.01}{0.00} & 69.7 & +6.3\ci{4.8}{7.9} & 63.2 & +9.5\ci{7.4}{11.6} \\
\bottomrule
\end{tabular}}
\caption{Three label classes (SST-5 classes 0, 2 and 4, two sources). Selective blocking and + names are changes relative to the native prompt and to complete isolation. Gray: interval includes zero.}
\label{tab:app-3class}
\end{table*}

\begin{table*}[t]
\centering\small
\adjustbox{max width=\textwidth}{\begin{tabular}{@{}lccccccc@{}}
\toprule
 & \multicolumn{3}{c}{$\Delta_B$, A-only reading (nats)} & \multicolumn{2}{c}{Accuracy (\%, points)} & \multicolumn{2}{c}{Accuracy (\%, points)} \\
\cmidrule(lr){2-4}\cmidrule(lr){5-6}\cmidrule(l){7-8}
 & Shared & B separate & Shared, path blocked & Native & Selective blocking & Complete isolation & + names \\
\midrule
Qwen3-8B & 0.46\ci{0.28}{0.64} & $-$0.09\ci{$-$0.22}{0.05} & 0.03\ci{$-$0.11}{0.17} & 77.5 & +14.4\ci{12.1}{16.8} & 72.1 & +6.2\ci{3.0}{9.3} \\
Qwen3-14B & 0.58\ci{0.41}{0.77} & $-$0.15\ci{$-$0.28}{$-$0.04} & 0.08\ci{$-$0.03}{0.19} & 86.4 & +10.5\ci{7.9}{13.1} & 71.9 & +12.4\ci{9.1}{15.7} \\
Mistral-7B & 0.29\ci{0.21}{0.37} & 0.00\ci{$-$0.05}{0.06} & 0.04\ci{$-$0.02}{0.09} & 79.9 & +10.9\ci{8.4}{13.4} & 66.5 & +4.3\ci{0.7}{8.2} \\
Llama-3.1-8B & 0.45\ci{0.33}{0.57} & $-$0.01\ci{$-$0.06}{0.04} & 0.13\ci{0.09}{0.18} & 74.9 & +16.7\ci{14.3}{19.0} & 71.5 & +7.6\ci{5.7}{9.5} \\
Gemma-2-2B & 0.14\ci{0.07}{0.20} & 0.04\ci{$-$0.01}{0.08} & 0.03\ci{$-$0.02}{0.07} & 80.9 & +6.9\ci{4.4}{9.6} & 68.5 & +4.7\ci{2.2}{7.4} \\
Gemma-2-9B & 0.65\ci{0.47}{0.82} & $-$0.02\ci{$-$0.08}{0.04} & 0.13\ci{0.07}{0.20} & 82.9 & +13.9\ci{11.0}{16.8} & 72.9 & +14.1\ci{10.8}{17.3} \\
\bottomrule
\end{tabular}}
\caption{Three sources (binary SST-5). $\Delta_B$: pull of B's convention on A's predictions; accuracy is averaged over the three requested sources.}
\label{tab:app-3src}
\end{table*}

\section{Use of AI assistants}
\label{app:ai}
We used AI assistants to help write and debug experiment code and to edit the text of the paper. All experimental designs, analyses and claims were checked by the authors against the raw results, and all references were verified against their published versions.

\end{document}